\documentclass[twoside,11pt]{article}

\usepackage[preprint]{jmlr2e}

\usepackage{lastpage}

\usepackage{amsmath,amsfonts,bm}

\def\eqref#1{equation~\ref{#1}}

\def\1{\bm{1}}

\def\ra{{\textnormal{a}}}

\def\rva{{\mathbf{a}}}

\def\rve{{\mathbf{e}}}

\def\rvu{{\mathbf{i}}}

\def\rvs{{\mathbf{s}}}

\def\rvu{{\mathbf{u}}}
\def\rvv{{\mathbf{v}}}
\def\rvw{{\mathbf{w}}}
\def\rvx{{\mathbf{x}}}
\def\rvy{{\mathbf{y}}}

\def\vtheta{{\bm{\theta}}}
\def\va{{\bm{a}}}
\def\vb{{\bm{b}}}

\def\vg{{\bm{g}}}

\def\vv{{\bm{v}}}
\def\vw{{\bm{w}}}
\def\vx{{\bm{x}}}

\def\mA{{\bm{A}}}
\def\mB{{\bm{B}}}

\def\mF{{\bm{F}}}

\def\mH{{\bm{H}}}
\def\mI{{\bm{I}}}

\def\mK{{\bm{K}}}

\def\mP{{\bm{P}}}
\def\mQ{{\bm{Q}}}
\def\mR{{\bm{R}}}

\def\mX{{\bm{X}}}
\def\mY{{\bm{Y}}}

\DeclareMathAlphabet{\mathsfit}{\encodingdefault}{\sfdefault}{m}{sl}
\SetMathAlphabet{\mathsfit}{bold}{\encodingdefault}{\sfdefault}{bx}{n}

\def\gA{{\mathcal{A}}}

\def\gI{{\mathcal{I}}}

\def\gM{{\mathcal{M}}}
\def\gN{{\mathcal{N}}}
\def\gO{{\mathcal{O}}}
\def\gP{{\mathcal{P}}}

\def\gS{{\mathcal{S}}}
\def\gT{{\mathcal{T}}}

\def\sP{{\mathbb{P}}}

\def\sR{{\mathbb{R}}}

\newcommand{\E}{\mathbb{E}}

\newcommand{\R}{\mathbb{R}}

\usepackage{algorithm}
\usepackage{algpseudocode}
\usepackage{amssymb}
\usepackage{mathtools}
\usepackage{booktabs}
\usepackage{multirow}
\usepackage{comment}
\usepackage{cleveref}

\newtheorem{assumption}{Assumption}

\usepackage{color}

\newcommand{\hossein}[1]{\textcolor{red}{Hossein: #1}}

\firstpageno{1}

\begin{document}

\title{KPG: Kalman Policy Gradient}

\author{
      \name Hossein Abdi \email hossein.abdi@manchester.ac.uk \\
      \addr Department of Computer Science\\
      The University of Manchester
      \AND
      \name Parsa Ghezelbash \email parsaghezelbash04@gmail.com \\
      \addr Department of Computer Science\\
      The University of Manchester
      \AND
      \name Angelo Cangelosi \email angelo.cangelosi@manchester.ac.uk \\
      \addr Department of Computer Science\\
      The University of Manchester
      \AND
      \name Mingfei Sun \email mingfei.sun@manchester.ac.uk \\
      \addr Department of Computer Science\\
      The University of Manchester
      }

\editor{My editor}

\maketitle

\begin{abstract}

We introduce \textbf{Kalman Policy Gradient (KPG)}, a novel policy optimization algorithm that formulates policy updates as a recursive state estimation problem. By leveraging the Kalman filtering recursion, KPG maintains a running estimate of the inverse preconditioner matrix without explicit matrix inversion. We prove rigorously that the resulting updates are mathematically equivalent to the Natural Policy Gradient (NPG) direction. 
On the theoretical side, we establish stationary convergence guarantees with a sample complexity of $\gO(\varepsilon^{-2})$ to reach an $\varepsilon$-stationary point, which matches standard rates for both PG and NPG methods. Furthermore, under standard regularity assumptions, we provide global convergence guarantees with a sample complexity of $\gO(\varepsilon^{-3})$, which matches NPG and improves over vanilla PG by one order of magnitude.
Empirically, we evaluate KPG on a diverse set of MuJoCo benchmarks. KPG consistently outperforms or matches strong baselines, including TRPO, PPO, K-FAC, and Diagonal Fisher, which demonstrates that recursive Kalman-based preconditioning offers a principled and computationally efficient path to natural gradient policy optimization.

\end{abstract}



\section{Introduction}
\label{sec:introduction}


Policy gradient (PG) methods have been established as a foundational backbone of modern deep reinforcement learning (RL) \citep{sutton1999policy}. They have demonstrated strong empirical performance in high-dimensional and continuous control tasks \citep{duan2016benchmarking}. Standard first-order policy gradient algorithms, such as REINFORCE \citep{williams1992simple}, perform updates along the Euclidean gradient of the expected return in parameter space \citep{sutton1998reinforcement}. These first-order methods are known to be sensitive to ill-conditioned curvature and parameterization-dependent update directions, which can lead to unstable optimization, high sample complexity, and convergence to suboptimal solutions \citep{kakade2001natural, bagnell2003covariant, liu2020improved}.

To address the limitations of first-order optimization, a broad class of curvature-aware methods has been developed to exploit the local geometry of the optimization landscape. These methods precondition the gradient using curvature information, which yields updates that better reflect the underlying structure of the parameter space. From a geometric perspective, this corresponds to optimization on a Riemannian manifold equipped with an appropriate metric tensor. In information geometry, the Fisher Information Matrix (FIM) defines a natural Riemannian metric on the manifold of probability distributions, which leads to methods such as Natural Policy Gradient (NPG)~\citep{kakade2001natural}. 
NPG produces updates that are invariant to smooth policy reparameterizations and more robust to ill-conditioned optimization landscapes \citep{amari1998natural}.

A parallel line of research in supervised learning has shown that, under an appropriate formulation, the covariance-tracking mechanism inherent in the Kalman filter can be interpreted as an online approximation of the Fisher information matrix on the parameter space induced by the statistical manifold of the model's predictive distribution \citep{ollivier2018online}. From this perspective, Kalman filter-based parameter estimation performs implicitly preconditioned updates that closely approximate the natural gradient direction defined by the geometry of the underlying probabilistic model \citep{ollivier2018online}. This geometric interpretation provides the benefit of adaptive curvature-aware optimization without requiring explicit estimation of the challenging Riemannian metric.

In reinforcement learning, however, Kalman estimation methods have been applied primarily to value-based methods, such as Kalman Temporal Differences \citep{geist2010kalman, arnaoutis2026generalized} and Kalman-based value estimation frameworks \citep{shashua2020kalman}, where the focus is on value function approximation rather than policy optimization. Although natural policy gradient suggests a potential connection between Kalman covariance estimation and the Fisher geometry of policy parameter spaces, how to establish such a connection for direct policy parameter estimation remains largely unexplored.

In this paper, we propose \textbf{Kalman Policy Gradient (KPG)}, which, to the best of our knowledge, is the first Kalman filter-based algorithm for direct policy optimization in the reinforcement learning literature. We formulate policy parameter optimization as a recursive state estimation problem and derive a Kalman filtering framework that recursively updates the policy parameters. 
We further establish a rigorous theoretical connection between Kalman filtering and natural policy gradient by proving that the covariance-tracking mechanism inherent in the KPG is mathematically equivalent to an online approximation of the Fisher information matrix on the policy parameter manifold. Consequently, the parameter updates produced by KPG closely approximate the natural policy gradient direction. 
Finally, we provide a comprehensive theoretical analysis of KPG. Under the standard framework of \citet{liu2020improved}, we establish both stationary and global convergence guarantees and derive the corresponding sample complexity bounds.

The primary contributions of this paper are as follows.
\begin{itemize}
    \item We propose Kalman Policy Gradient (KPG), which is the first Kalman-based policy gradient method in reinforcement learning.
    \item We prove that the proposed KPG update is mathematically equivalent to the Natural Policy Gradient direction.
    \item We establish formal guarantees for stationary convergence and characterize the sample complexity required to reach an $\varepsilon$-stationary point as $\gO(\varepsilon^{-2})$, which matches the standard rates achieved by PG and NPG methods.
    \item We further provide formal guarantees for global convergence under standard regularity assumptions, with a sample complexity of $\gO(\varepsilon^{-3})$. This rate matches that of NPG methods and improves over the PG algorithm by one order of magnitude.
    

    \item We empirically demonstrate strong performance of KPG across a diverse set of MuJoCo \citep{todorov2012mujoco} benchmarks. The results demonstrate that KPG outperforms standard policy gradient baselines, including TRPO \citep{schulman2015trust}, PPO \citep{schulman2017proximal}, K-FAC \citep{martens2015optimizing, wu2017scalable}, and Diagonal Fisher approximation \citep{kakade2001natural}.
    

\end{itemize}

The remainder of this paper is organized as follows. Section \ref{sec:related} reviews related work on the connection between Kalman filtering and natural gradient methods, as well as on the application of Kalman filtering to reinforcement learning. Section \ref{sec:preliminaries} introduces the
necessary background, including the policy gradient and natural policy
gradient formulations, as well as the recursive Kalman filter. Section \ref{sec:methodology}
presents our proposed Kalman Policy Gradient (KPG) algorithm and proves its
equivalence to the online natural policy gradient update. Section \ref{sec:convergence_analysis} provides
a theoretical convergence analysis of KPG, establishing both stationary and
global convergence guarantees, along with a discussion of the bias--variance
trade-off inherent to its recursive preconditioner. Section \ref{sec:experiments} presents our
empirical evaluation: we first use a toy bandit example to visually compare
KPG's update directions against analytical and empirical NPG, then evaluate
KPG against baselines on MuJoCo continuous-control
benchmarks, followed by a wall-clock runtime analysis and a hyperparameter
sensitivity study. Finally, Section \ref{sec:conclusion} concludes the paper and discusses
directions for future work.


\section{Related Work}
\label{sec:related}

\paragraph{Kalman-Based Optimization and Natural Gradients.}
The Kalman filter \citep{welch1995introduction} is a foundational recursive state estimator in control theory.
Kalman filtering was applied to neural network training nearly three decades before its information-geometric interpretation. \citet{singhal1989training} modeled network parameters as latent states and used the extended Kalman filter (EKF) to estimate them recursively from a stream of input-output observations. 
\citet{puskorius1991decoupled} subsequently extended this framework with a decoupled EKF formulation. These early works demonstrated that Kalman-based training outperforms first-order backpropagation in convergence speed, but did not provide a theoretical explanation for its curvature-aware updates.
\citet{ollivier2018online} closed this gap by proving that Kalman filtering for model parameter estimation is exactly equivalent to an online natural gradient descent step on the model's log-likelihood.
Building on this equivalence, a growing body of work has adapted the Kalman-filtering perspective to modern, high-dimensional models. \citet{chang2022diagonal} study diagonal covariance approximations to the EKF for online training of Bayesian neural networks. \citet{chang2023low} propose a low-rank plus diagonal factorization (LOFI) that reformulates the filtering recursion so it can be applied to networks with millions of parameters. 
\citet{abdi2024loko} introduce a low-rank Kalman optimizer (LOKO) for online fine-tuning of large language models, and \citet{abdi2025bayesian} extend this framework to vision-language CLIP models.
\citet{dash2026gradient} propose a regularization for the Kalman formulation that is equivalent to gradient-regularized natural gradients.
\citet{duranmartin2024outlier} improve stability under noisy or corrupted gradients by replacing the Gaussian likelihood with a generalized Bayes update. \citet{wagner2023kalman} derive closed-form Kalman updates for Bayesian neural network training that avoid the linearization error of the EKF for piecewise-linear activation functions. 
And finally, \citet{bencomo2023implicit} show that popular adaptive first-order optimizers such as Adam can themselves be recovered as approximate maximum-a-posteriori filters under a particular choice of process and observation noise.
\emph{Key differences from our method:}
These works demonstrate the effectiveness of Kalman-based optimization in supervised learning and establish its information-geometric interpretation through its equivalence to natural gradient descent. However, whether a similar equivalence exists for policy optimization in reinforcement learning remains an open question. Our work fills this gap by proposing a Kalman formulation whose updates exactly recover the online natural policy gradient.

\paragraph{Kalman Filtering in Reinforcement Learning.}
Within reinforcement learning, applications of Kalman filtering have concentrated almost exclusively on \emph{value-function estimation} or on \emph{smoothing} auxiliary RL signals, rather than on direct \emph{policy optimization}. \citet{szita2003kalman} were the first to cast reinforcement learning within a Kalman filtering framework and treat value-function approximation as a state-estimation problem. This line was substantially generalized by the Kalman Temporal Differences (KTD) framework of \citet{geist2009kalman} and \citet{geist2010kalman}, which formulates value-function learning as recursive state estimation and yields the KTD-V, KTD-SARSA, and KTD-Q family of algorithms for both linear and nonlinear function approximators, and which was recently extended to nonlinear models and
non-Gaussian probability distributions by \citet{arnaoutis2026generalized}. \citet{shashua2017deep} extended Kalman-based value estimation to deep architectures via a robust filtering formulation, and \citet{shashua2019trust,shashua2020kalman} developed Kalman-based trust-region value optimization for tracking the uncertainty of value parameters. \citet{totaro2021fast} proposed a stochastic Kalman gradient estimator coupled with a low-rank update to enable scalable optimization of nonlinear value-function approximators. More recently, \citet{shih2024fast} improved the computational efficiency of value tracking within the KTD framework.
A second, more recent thread of works employs Kalman filtering not to estimate the value function itself, but as a smoothing mechanism for other RL signals. \citet{he2026online} introduced a causal variant of Kalman filtering designed to smooth noise spikes and produce more stable and effective policy updates. \citet{xia2026kscore} applied a Kalman filter to reward normalization to estimate a smoothed, adaptive baseline from the return signal, which improved convergence speed and stability on low-dimensional control tasks. In a similar spirit, \citet{wang2025kalman} proposed Kalman Filter Enhanced Group Relative Policy Optimization (KRPO), which replaces the naive group-mean baseline in GRPO with a Kalman-filtered estimate of the latent reward mean and its associated uncertainty for language-model reasoning tasks.
\emph{Key differences from our method:} The Kalman-RL literature surveyed above applies the Kalman filter either to estimate value parameters or to smooth noisy RL signals rather than to policy optimization. In contrast, KPG closes this gap by formulating policy optimization itself as a recursive state-estimation problem, and applies the filter directly to the policy parameters. We further provide a rigorous theoretical analysis showing that, under the KPG formulation, the Kalman update mathematically recovers the natural policy gradient in an online fashion. In addition, we establish stationary and global convergence guarantees and derive the sample complexity required to achieve them.



\section{Preliminaries and Background}
\label{sec:preliminaries}

\subsection{Problem Statement}
\label{subsec:problem}

We consider a sequential decision-making problem described by a Markov Decision Process (MDP) \citep{bellman1957markovian}. An MDP is formally characterized by the tuple $\gM = \langle \gS, \gA, \sP, R, \rho, \gamma \rangle$, where $\gS$ denotes the set of states and $\gA$ denotes the set of actions available to the agent.
The transition dynamics are characterized by the Markov kernel $\sP(\rvs_{t+1} \mid \rvs_t, \rva_t): \gS \times \gA \rightarrow \gP(\gS)$, which specifies the probability distribution over next states given the current state-action pair $(\rvs_t, \rva_t)$. Here, $\rvs \in \gS \subseteq \sR^{d_s}$ and $\rva \in \gA \subseteq \sR^{d_a}$ denote the state and action vectors, respectively. The reward function $r(\rvs_t,\rva_t):\gS \times \gA \rightarrow [-R_{\max},R_{\max}]$ is assumed to be bounded, with $r_t = r(\rvs_t,\rva_t)$ representing the immediate reward received at time step $t$. The initial state distribution is denoted by $\rho$, and $\gamma \in [0,1)$ is the discount factor that determines the relative importance of future rewards compared to immediate rewards.


Starting from an initial state $\rvs_0 \sim \rho$, an agent interacts with an environment by selecting actions through a policy $\pi$. At each time step $t$, taking action $\rva_t \sim \pi(\cdot \mid \rvs_t)$ yields a reward $r_t = r(\rvs_t,\rva_t)$ and causes the environment to transition to a new state $\rvs_{t+1} \sim \sP(\cdot \mid \rvs_t,\rva_t)$. The objective is to find an optimal policy $\pi^*$ from a parameterized family $\{\pi_\theta : \vtheta \in \sR^n\}$ that maximizes the expected discounted return:
\begin{equation}
\label{eq:objective}
    J(\pi_{\theta}) = \E_{\tau \sim p_\rho^{\pi_\theta}} \bigg[ \sum_{t=0}^{\infty} \gamma^t r(\rvs_t, \rva_t) \bigg],
\end{equation}
where for notational convenience, we denote $J(\pi_{\theta})$ by $J(\vtheta)$. Furthermore, here, $\tau = (\rvs_0, \rva_0, \rvs_1, \rva_1, \ldots)$ denotes an infinite trajectory sampled from $p_\rho^{\pi_\theta}$, the probability measure induced by policy $\pi_\theta$ and initial state distribution $\rho$.
The probability measure for any finite-length sequence $\gT \ge 0$ is defined by the following product:
\begin{equation*}
\label{eq:trajectory_visitation}
    p_\rho^{\pi_\theta} (\tau_\gT) := \rho(\rvs_0) \prod_{t=0}^{\gT-1} \pi_{\theta}(\rva_t \mid \rvs_t)\, \sP(\rvs_{t+1} \mid \rva_t, \rvs_t).
\end{equation*}



%
%
%

\subsection{Natural Policy Gradient}
\label{subsec:npg}
Define the advantage function as $A^{\pi_\theta}(\rvs, \rva) = Q^{\pi_\theta}(\rvs, \rva) - V^{\pi_\theta}(\rvs)$. Here, the action-value function and the state-value function are correspondingly defined as:
\begin{equation*}
\label{eq:q_v}
    Q^{\pi_\theta}(\rvs, \rva) = \mathbb{E}_{\tau \sim p_\rho^{\pi_\theta}} \bigg[ \sum_{t=0}^{\infty} \gamma^t r(\rvs_t, \rva_t) | \rvs_0 = \rvs, \rva_0 = \rva \bigg], 
    \; \;
    V^{\pi_\theta}(\rvs) = \mathbb{E}_{\tau \sim p_\rho^{\pi_\theta}} \bigg[ \sum_{t=0}^{\infty} \gamma^t r(\rvs_t, \rva_t) | \rvs_0 = \rvs \bigg].
\end{equation*}
Based on the Policy Gradient theorem \citep{sutton1998reinforcement, agarwal2021theory}, the unbiased policy gradient can be written as:
%
%
\begin{equation}
\label{eq:policy_gradient}
\nabla_{\theta} J(\vtheta) = \frac{1}{1 - \gamma} \mathbb{E}_{\rvs \sim d_\rho^{\pi_\theta}, \rva \sim \pi_\theta} \left[ \nabla_{\theta} \log \pi_{\theta}(\rva|\rvs) A^{\pi_\theta}(\rvs, \rva) \right].
\end{equation}
Here, $d_\rho^{\pi_\theta}(\rvs)$ represents the discounted state visitation distribution measure induced by policy $\pi_\theta$ and the initial state distribution $\rho$. It is formally defined as:
\begin{equation*}
\label{eq:state_visitation}
    d_\rho^{\pi_\theta}(\rvs) := (1 - \gamma) \E_{\rvs_0 \sim \rho} \bigg[ \sum_{t=0}^{\infty} \gamma^t \sP(\rvs_t = \rvs | \rvs_0, \pi_\theta) \bigg].
\end{equation*}
The coefficient $(1 - \gamma)$ serves as a normalization factor to ensure that the measure integrates into 1 and thereby forms a valid probability distribution over the state space.

%
%
%
In practical methods, the state-value function is approximated using a learned parametric baseline $V_{\phi}(\rvs_{t})$. Given this baseline, the advantage is estimated as:
\begin{equation}
\label{eq:advantage}
    \hat{A}(\rvs_{t},\rva_{t}) = r(\rvs_{t},\rva_{t}) + \gamma V_{\phi}(\rvs_{t+1}) - V_{\phi}(\rvs_{t}).
\end{equation}

Building upon the PG theorem, the natural policy gradient parameter update is given by:
\begin{equation}
\label{eq:npg}
    \vtheta_{i+1} = \vtheta_i + \eta_i \cdot \mF_\rho^\dagger(\vtheta_i) \nabla_{\theta} J(\vtheta_i).
\end{equation}
Here, $\eta_i$ is the adaptive learning rate, and $\mF_\rho^\dagger(\vtheta_i)$ denotes the Moore–Penrose pseudo-inverse of the Fisher Information Matrix, which represents the Riemannian metric tensor that encodes the local geometric structure of the parameter space and, consequently, the curvature of the objective landscape. In this formulation, $\mF_\rho^\dagger(\vtheta_i)$ acts as a preconditioner for the Euclidean gradient $\nabla_{\theta} J(\vtheta_i)$ to rescale and reorient the update direction toward the steepest descent direction in the induced Riemannian geometry. Assuming standard regularity conditions--such as the differentiability of the policy $\pi_{\theta}(\rva \mid \rvs)$--the FIM is formally defined as:
\begin{equation}
\label{eq:fim}
    \mF_\rho(\vtheta) = \mathbb{E}_{\rvs \sim d_\rho^{\pi_\theta}, \rva \sim \pi_\theta(\cdot|\rvs)} \left[ \nabla_{\theta} \log \pi_{\theta}(\rva|\rvs) \; \nabla_{\theta} \log \pi_{\theta}(\rva|\rvs)^\top \right].
\end{equation}
%
%


Natural policy gradients can be equivalently formulated as a least-squares regression problem \citep{kakade2001natural}, which is closely related to the \textit{compatible function approximation} framework of \citet{sutton1999policy}. Specifically, the parameter vector $\vw^*$ is defined as the unique minimizer (under standard regularity conditions) of the following mean-squared error (MSE) objective:
%
%
\begin{equation}
\label{eq:compatible_function_approximation}
    \vw^* \in \underset{\vw}{\mathrm{argmin}} \; \E_{\rvs \sim d_\rho^{\pi_\theta}, \rva \sim \pi_\theta(\cdot|\rvs)} \left[ \left( A^{\pi_\theta}(\rvs, \rva) - (1 - \gamma)\vw^\top \nabla_\theta \log \pi_\theta(\rva|\rvs) \right)^2 \right].
\end{equation}
%
As a straightforward consequence of the first-order optimality conditions of this objective, the NPG update direction can be expressed as:
\begin{equation}
\label{eq:npg_compatible_function}
    \mF_\rho^\dagger(\vtheta) \nabla_{\theta} J(\vtheta) = 
    \frac{1}{1-\gamma} \vw^* .
\end{equation}
Framing the NPG update in this manner enables a practical methodology for approximate NPG updates via Kalman filtering, for which the underlying regression problem is solved using state estimation techniques.


\subsection{Kalman Filter (KF)}
\label{subsec:kf}

Consider the general parameter estimation framework. The evolution of the system and measurement generation are governed by the following equations:
\begin{subequations}
\label{eq:state_estimation_model}
    \begin{align}
    \label{eq:transition_function}
        \rvx_{i} &= \mA_i \rvx_{i-1} + \mB_i \rvu_{i} + \rvw_i ,
        \\
        \label{eq:observation_function}
        \rvy_i &= \mH_i \rvx_{i} + \rvv_i .
    \end{align}
\end{subequations}
Here, $\rvx_i \in \R^n$, $\rvy_i \in \R^N$, and $\rvu_k \in \R^m$ denote latent state, measurement, and input vectors in iteration $i$, respectively. 
Within this framework, $\mA_i$ and $\mB_i$ denote the parameter-transition and control-input matrices, respectively, while $\mH_i$ represents the observation matrix.
Furthermore, $\rvw_i \sim \gN(0, \mQ_i)$ and $\rvv_i \sim \gN(0, \mR_i)$ represent the process and measurement noises, respectively, which are assumed to be zero-mean white Gaussian noise with known covariance matrices.
To estimate the latent states of the dynamic system, we employ the well-established recursive Kalman Filter (KF) algorithm \citep{kalman1960new}.
The implementation involves the following steps:
\begin{itemize}
    \item \textbf{Prediction Phase:}
        \begin{align*} 
            \hat{\rvx}_{i|i-1} &= \mA_i \hat{\rvx}_{i-1} + \mB_i \rvu_{i}
            \\
            \mP_{i|i-1} &= \mA_i \mP_{i-1} \mA_i^{\top} + \mQ_i
        \end{align*}
    where $\hat{\rvx}_{i|i-1}$ and $\mP_{i|i-1}$ represent the \textit{a priori} predicted latent states and their associated covariance matrix, respectively. 
    
    \item \textbf{Update Phase:}
        \begin{align*} 
            \mK_i &= \mP_{i|i-1} \mH_i^{\top} (\mH_i \mP_{i|i-1} \mH_i^{\top} + \mR_i)^{-1}
            \\
            \hat{\rvx}_{i} &= \hat{\rvx}_{i|i-1} + \mK_i \rve_i
            \\
            \mP_{i} &= \mP_{i|i-1} - \mK_i \mH_i \mP_{i|i-1}
        \end{align*}
    where $\mK_i$ is the Kalman gain, and the vector $\rve_i$ denotes the \emph{innovation} (or measurement residual).
    Ultimately, $\hat{\rvx}_{i+1}$ and $\mP_{i+1}$ yield the \textit{a posteriori} latent state estimate and covariance matrix.
\end{itemize}


\section{Methodology}
\label{sec:methodology}



\subsection{Kalman Policy Gradient (KPG)}
\label{subsec:kpg_algorithm}
The Kalman filter provides a principled framework for estimating unknown quantities from noisy observations. \citet{ollivier2018online} demonstrated that supervised learning tasks -- including classification and regression -- can be formulated within the Kalman filter framework, which produces updates equivalent to natural gradient descent. Building on the equivalence between the natural policy gradient and the regression problem (\autoref{eq:compatible_function_approximation}), we show that, through a careful choice of filter matrices and parameters, the Kalman filter framework extends naturally to policy optimization. Specifically, by treating the policy parameters as the latent states and the empirical advantage estimates -- collected from trajectory rollouts -- as noisy observations, the resulting filter updates recover the natural policy gradient.

We cast the policy parameters $\vtheta \in \R^n$ as the latent states of the dynamical system defined in \autoref{eq:state_estimation_model}. 
Assuming that the policy parameters evolve slowly and smoothly across optimization steps, we set the state-transition matrix to the identity matrix $\mA_i = \mI_n$ and the control-input matrix to zero $\mB_i = \mathbf{0}$.
At each optimization step $i$, the agent interacts with the environment to collect a mini-batch of $N$ state-action transitions. 
The empirical advantage estimates, obtained as noisy observations from trajectory rollouts, form the innovation vector $\rve_i \in \R^N$, while the observation matrix $\mH_i \in \R^{N \times n}$ is constructed from the concatenated policy score functions.
We further set the measurement-noise covariance to $\mR_i=R\cdot\mI_N$, and the process-noise covariance to $\mQ_i = \mathbf{0}$. Specifically, $\rve_i$ and $\mH_i$ are defined as follows:

%
%
\begin{equation}
\label{eq:kpg_measurements}
    \rve_i = \frac{1}{N (1 - \gamma)} \begin{bmatrix} \hat{A}_{i,1} \\ \hat{A}_{i,2} \\ \vdots \\ \hat{A}_{i,N} \end{bmatrix}, \quad
    \mH_i = \frac{1}{N} \begin{bmatrix} \nabla_\theta \log \pi_{\theta_{i-1}}(\rva_{i,1} \mid \rvs_{i,1})^\top \\ \nabla_\theta \log \pi_{\theta_{i-1}}(\rva_{i,2} \mid \rvs_{i,2})^\top \\ \vdots \\ \nabla_\theta \log \pi_{\theta_{i-1}}(\rva_{i,N} \mid \rvs_{i,N})^\top \end{bmatrix}.
\end{equation}
Due to the highly non-stationary nature of the policy optimization landscape -- where the true Fisher Information Matrix evolves alongside the policy parameters \citep{muller2024geometry} -- a classical Kalman filter is inadequate, as its covariance matrix would monotonically decay and prematurely stop learning. To ensure the algorithm remains responsive to recent curvature information, we incorporate a fading memory factor, $\lambda_i \in [0, 1)$. By inflating the prior covariance matrix, $P_{i|i-1}$, using a factor of $(1-\lambda_i)^{-1}$ during the prediction phase, we progressively discount historical observations and enable continuous tracking of the local geometry.
Consequently, the \emph{Prediction} step of KPG is given by:
\begin{equation}
\label{eq:fading_p}
    \mP_{i|i-1} = \frac{1}{1-\lambda_i} \mP_{i-1}
\end{equation}
Furthermore, we introduce a scaled innovation term, $\tilde{\rve}_i = \kappa_i \rve_i$, where $\kappa_i$ is an innovation scaling factor. As shown later, $\kappa_i$ plays the role of the learning rate $\eta_i$ in conventional policy gradient methods.
Therefore, the \emph{Update} step in KPG proceeds as follows:
\begin{subequations}
    \begin{align}
        \label{eq:kpg_gain}
        \mK_i &= \mP_{i|i-1} \mH_i^\top \left( \mH_i \mP_{i|i-1} \mH_i^\top + \mR_i \right)^{-1}
        \\
        \label{eq:kpg_parameter_update}
        \vtheta_i &= \vtheta_{i-1} + \mK_i \tilde{\rve}_i
        \\
        \label{eq:kpg_covariance_update}
        \mP_i &= \mP_{i|i-1} - \mK_i \mH_i \mP_{i|i-1}
    \end{align}
\end{subequations}

The resulting Kalman Policy Gradient (KPG) algorithm is summarized in Algorithm~\autoref{alg:kpg}.
KPG exploits the recursive nature of Kalman update to obtain an optimal update direction $\vw^i = \mK_i \tilde{\rve}_i$ that inherently preconditions the policy gradient ($\mK_i \tilde{\rve}_i \equiv \kappa_i \mP_i \hat{\vg}_i$). In the following section, we rigorously establish that this procedure is mathematically equivalent to the Online Natural Policy Gradient.



\begin{algorithm}[H]
\caption{Kalman Policy Gradient (KPG)}
\label{alg:kpg}
\begin{algorithmic}[1]
\State \textbf{Input:} Initial parameters $\vtheta_0$, initial covariance $\mP_0$, batch size $N$, number of iterations $\gI$, observation noise scalar $R$.
\State \textbf{Hyperparameters:} Innovation scaling factors $\{\kappa_i\}$, fading memory factors $\{\lambda_i \in [0,1)\}$.
\For{$i=1, 2, \dots, \gI$}
    \State \textbf{Observation:} 
    \State Collect a mini-batch of $N$ state-action transition samples using the current policy $\pi_{\theta_{i-1}}$.
    \State Compute the empirical advantages $\{\hat{A}_{i,1}, \hat{A}_{i,2}, ..., \hat{A}_{i,N}\}$. \hfill $\triangleright$ \autoref{eq:advantage}
    \State Construct the innovation vector $\rve_i$ and the observation matrix $\mH_i$. \hfill $\triangleright$ \autoref{eq:kpg_measurements}
    \State Compute the scaled innovation:
    $\tilde{\rve}_i = \kappa_i \rve_i$

    \vspace{0.5em}
    
    \State \textbf{Prediction Phase:} 
    \State Compute the prior covariance matrix:
    $\mP_{i|i-1}$ \hfill $\triangleright$ \autoref{eq:fading_p}

    \vspace{0.5em}
           
    \State \textbf{Update Phase:}
    \State Set the measurement noise covariance matrix: $\mR_i = R \cdot \mI_N$
    \State Compute the Kalman Gain matrix: 
    $\mK_i$ \hfill $\triangleright$ \autoref{eq:kpg_gain} 

    \State Update the policy parameters: 
    $\vtheta_i = \vtheta_{i-1} + \mK_i \tilde{\rve}_i$ \hfill $\triangleright$ \autoref{eq:kpg_parameter_update}
    
    \State Compute the posterior covariance matrix: 
    $\mP_i = \mP_{i|i-1} - \mK_i \mH_i \mP_{i|i-1}$ \hfill $\triangleright$ \autoref{eq:kpg_covariance_update}
   
\EndFor
\end{algorithmic}
\end{algorithm}


\subsection{Equivalence of KPG with Online NPG}
\label{subsec:equivalence}


To establish the equivalence between KPG and Online NPG, we show that the recursive update equations of KPG can be written in the same form as the standard Online NPG optimization updates, analogous to the derivation presented by \citet{ollivier2018online} in the context of supervised learning. 

\begin{definition}[Online Natural Policy Gradient]
\label{def:online_npg}
Let $\hat{\vg}_i$ be the empirical mini-batch policy gradient and $\hat{\mF}_i$ be the empirical mini-batch Fisher Information Matrix, estimated by $N$ state-action transitions in iteration $i$:
\begin{subequations}
\begin{align}
    \hat{\vg}_i &= \frac{1}{N (1 - \gamma)} \sum_{j=1}^N \nabla_\theta \log \pi_{\theta_{i-1}}(\rva_{i,j} \mid \rvs_{i,j}) \hat{A}_{i,j}, \label{eq:empirical_g} \\
    \hat{\mF}_i &= \frac{1}{N} \sum_{j=1}^N \nabla_\theta \log \pi_{\theta_{i-1}}(\rva_{i,j} \mid \rvs_{i,j}) \nabla_\theta \log \pi_{\theta_{i-1}}(\rva_{i,j} \mid \rvs_{i,j})^\top. \label{eq:empirical_f}
\end{align}
\end{subequations}
The Online NPG parameter update with learning rate $\eta_i$ and Fisher moving average weight $\beta_i \in (0, 1]$ is defined as below, with initial Fisher $\bar{\mF}_0$:
\begin{subequations}
\begin{align}
    \bar{\mF}_i &= (1 - \beta_i) \bar{\mF}_{i-1} + \beta_i \hat{\mF}_i, \label{eq:online_npg_g_update} \\
    \vtheta_i &= \vtheta_{i-1} + \eta_i \bar{\mF}_i^{-1} \hat{\vg}_i. \label{eq:online_npg_theta_update}
\end{align}
\end{subequations}
\end{definition}

\begin{theorem}[Equivalence of KPG and Online NPG]
\label{thm:kpg_npg_equivalence}
Let the measurement noise covariance scalar be set to $R = \frac{1}{N}$, so that $\mR_i = \frac{1}{N} \mI_N$. Then, for any sequence of learning rates $\{\eta_i\}$ and Fisher moving average weight $\{\beta_i\}$, the Kalman Policy Gradient (Algorithm \ref{alg:kpg}) and the Online Natural Policy Gradient (Definition \ref{def:online_npg}) generate identical parameter updates at every iteration, provided the following hyperparameter mapping holds:
\begin{subequations}
\begin{align}
    \kappa_i &= \frac{\eta_i}{\beta_i}, \label{eq:mapping_kappa} \\
    1 - \lambda_i &= \frac{\beta_{i-1}}{\beta_i} - \beta_{i-1}, \label{eq:mapping_lambda}
\end{align}
\end{subequations}
Under this mapping, the exact scaling relationship $\bar{\mF}_i = \beta_i \mP_i^{-1}$ is preserved for all $i$.
\end{theorem}


\begin{proof}
We begin by proving a fundamental algebraic identity for the Kalman gain matrix.
Post-multiplying both sides of the Kalman gain in \autoref{eq:kpg_gain} by the invertible matrix $(\mH_i \mP_{i|i-1} \mH_i^\top + \mR_i)$ yields:
\begin{equation*}
    \mK_i \left( \mH_i \mP_{i|i-1} \mH_i^\top + \mR_i \right) = \mP_{i|i-1} \mH_i^\top.
\end{equation*}
Expanding the left-hand side and rearranging terms isolates the measurement noise product:
\begin{align*}
    \mK_i \mH_i \mP_{i|i-1} \mH_i^\top + \mK_i \mR_i &= \mP_{i|i-1} \mH_i^\top, \nonumber \\
    \mK_i \mR_i &= \mP_{i|i-1} \mH_i^\top - \mK_i \mH_i \mP_{i|i-1} \mH_i^\top, \nonumber \\
    \mK_i \mR_i &= (\mP_{i|i-1} - \mK_i \mH_i \mP_{i|i-1}) \mH_i^\top.
\end{align*}
Substituting the KPG posterior covariance update from \autoref{eq:kpg_covariance_update} directly into the right-hand side yields:
\begin{equation}
\label{eq:gain_covariance_identity}
    \mK_i \mR_i = \mP_i \mH_i^\top \implies \mK_i = \mP_i \mH_i^\top \mR_i^{-1}.
\end{equation}

Next, we analyze the filter metrics under the proposed observation model layout. By applying the Woodbury matrix identity to the posterior covariance expression (\autoref{eq:kpg_covariance_update}), the corresponding evolution of the precision matrix can be expressed as follows \citep{ollivier2018online}:
\begin{equation*}
\label{eq:precision_woodbury}
    \mP_i^{-1} = \mP_{i|i-1}^{-1} + \mH_i^\top \mR_i^{-1} \mH_i.
\end{equation*}
Given the prior covariance matrix from \autoref{eq:fading_p}, its inverse yields $\mP_{i|i-1}^{-1} = (1-\lambda_i) \mP_{i-1}^{-1}$. Substituting $\mH_i$ from \autoref{eq:kpg_measurements} and $\mR_i = \frac{1}{N} \mI_N$ into the observation precision term:
\begin{align*}
    \mH_i^\top \mR_i^{-1} \mH_i &= \frac{1}{N} \begin{bmatrix} \nabla_\theta \log \pi_{\theta_{i-1}}(\rva_{i,1} \mid \rvs_{i,1})^\top \\ \nabla_\theta \log \pi_{\theta_{i-1}}(\rva_{i,2} \mid \rvs_{i,2})^\top \\ \vdots \\ \nabla_\theta \log \pi_{\theta_{i-1}}(\rva_{i,N} \mid \rvs_{i,N})^\top \end{bmatrix}^\top (N \mI_N) \frac{1}{N} \begin{bmatrix} \nabla_\theta \log \pi_{\theta_{i-1}}(\rva_{i,1} \mid \rvs_{i,1})^\top \\ \nabla_\theta \log \pi_{\theta_{i-1}}(\rva_{i,2} \mid \rvs_{i,2})^\top \\ \vdots \\ \nabla_\theta \log \pi_{\theta_{i-1}}(\rva_{i,N} \mid \rvs_{i,N})^\top \end{bmatrix} \nonumber \\
    &= \frac{1}{N} \sum_{j=1}^N \nabla_\theta \log \pi_{\theta_{i-1}}(\rva_{i,j} \mid \rvs_{i,j}) \nabla_\theta \log \pi_{\theta_{i-1}}(\rva_{i,j} \mid \rvs_{i,j})^\top = \hat{\mF}_i.
\end{align*}
Thus, the precision matrix update maps exactly to:
\begin{equation*}
\label{eq:precision_unrolled}
    \mP_i^{-1} = (1-\lambda_i) \mP_{i-1}^{-1} + \hat{\mF}_i.
\end{equation*}
Multiplying this equation by the scalar moving average coefficient $\beta_i$ yields:
\begin{equation*}
    \beta_i \mP_i^{-1} = (1-\lambda_i) \beta_i \mP_{i-1}^{-1} + \beta_i \hat{\mF}_i.
\end{equation*}
Imposing the scaling relation $\bar{\mF}_i = \beta_i \mP_i^{-1}$, this expression can be rewritten as:
\begin{equation*}
    \bar{\mF}_i = (1-\lambda_i) \frac{\beta_i}{\beta_{i-1}} \bar{\mF}_{i-1} + \beta_i \hat{\mF}_i.
\end{equation*}
Substituting $(1-\lambda_i)$ using \autoref{eq:mapping_lambda} yields:
\begin{equation*}
    \bar{\mF}_i = (1-\beta_i)\bar{\mF}_{i-1} + \beta_i \hat{\mF}_i,
\end{equation*}
which recovers the standard exponential moving average form of the Fisher estimate in \autoref{eq:online_npg_g_update}.

Finally, we unroll the KPG parameter update sequence starting directly from the core update rule in \autoref{eq:kpg_parameter_update}.
Substituting the scaled innovation definition $\tilde{\rve}_i = \kappa_i \rve_i$ and our derived gain identity from \autoref{eq:gain_covariance_identity} transforms the parameter update rule into:
\begin{equation*}
    \vtheta_i = \vtheta_{i-1} + \kappa_i \left( \mP_i \mH_i^\top \mR_i^{-1} \right) \rve_i = \vtheta_{i-1} + \kappa_i \mP_i \left( \mH_i^\top \mR_i^{-1} \rve_i \right).
\end{equation*}
Evaluating the inner product of the observation components ($\mH_i$ and $\rve_i$) from \autoref{eq:kpg_measurements} yields:
\begin{align*}
    \mH_t^\top \mR_i^{-1} \rve_i &= \frac{1}{N} \begin{bmatrix} \nabla_\theta \log \pi_{\theta_{i-1}}(\rva_{i,1} \mid \rvs_{i,1})^\top \\ \nabla_\theta \log \pi_{\theta_{i-1}}(\rva_{i,2} \mid \rvs_{i,2})^\top \\ \vdots \\ \nabla_\theta \log \pi_{\theta_{i-1}}(\rva_{i,N} \mid \rvs_{i,N})^\top \end{bmatrix}^\top (N \mI_N) \; \frac{1}{N (1 - \gamma)} \begin{bmatrix} \hat{A}_{i,1} \\ \hat{A}_{i,2} \\ \vdots \\ \hat{A}_{i,N} \end{bmatrix} \nonumber \\
    &= \frac{1}{N (1 - \gamma)} \sum_{j=1}^N \nabla_\theta \log \pi_{\theta_{i-1}}(\rva_{i,j} \mid \rvs_{i,j}) \hat{A}_{i,j} = \hat{\vg}_i.
\end{align*}
Thus, the KPG parameter update transforms to the following policy gradient preconditioning form:
\begin{equation*}
    \vtheta_i = \vtheta_{i-1} + \kappa_i \mP_i \hat{\vg}_i.
\end{equation*}
Using the tracking matrix identity $\mP_i = \beta_i \bar{\mF}_i^{-1}$, we substitute the preconditioner directly into the update configuration:
\begin{equation*}
    \vtheta_i = \vtheta_{i-1} + \kappa_i \left( \beta_i \bar{\mF}_i^{-1} \right) \hat{\vg}_i = \vtheta_{i-1} + (\kappa_i \beta_i) \bar{\mF}_i^{-1} \hat{\vg}_i.
\end{equation*}
Substituting the step size mapping property $\eta_i = \kappa_i \beta_i$ from \autoref{eq:mapping_kappa} returns:
\begin{equation*}
    \vtheta_i = \vtheta_{i-1} + \eta_i \bar{\mF}_i^{-1} \hat{\vg}_i.
\end{equation*}
This expression exactly matches the parameter update rule of the Online NPG algorithm in \autoref{eq:online_npg_theta_update}, thereby completing the proof.
\end{proof}


\section{Convergence Analysis}
\label{sec:convergence_analysis}

In this section, we rigorously analyze the sample complexity of KPG for both stationary and global convergence. Our analysis builds upon the theoretical framework of \citet{liu2020improved} and adopts the standard regularity assumptions commonly used in the analysis of policy gradient methods. We state all assumptions and preliminary lemmas precisely in the following subsection. We first derive the sample complexity bound for stationary convergence and then establish the corresponding global convergence guarantee.

\subsection{Assumptions and Lemmas}
\label{subsec:assumptions_lemmas}

Following \citep{liu2020improved}, we impose standard regularity conditions on the Markov Decision Process and the policy parameterization. These assumptions include bounded rewards, bounded and Lipschitz-continuous score functions, and appropriate conditions on the Fisher information matrix. We further introduce several KPG-specific regularity conditions that are required for the convergence analysis.
Throughout our analysis, we rely on conditional expectations to bound the variance of our stochastic estimators. Let $\E_{i-1}[\cdot] := \E[\cdot \mid \vtheta_0, \dots, \vtheta_{i-1}]$ denote the expectation conditioned on the history of the optimization process up to step $i-1$. Unless otherwise specified, $\E[\cdot]$ without a subscript denotes the total expectation over the entire trajectory. We formalize our requirements through five fundamental assumptions.

\begin{assumption}[Bounded Reward]
\label{assump:bounded_reward}
The reward function is uniformly bounded. There exists a constant $R_{\max} > 0$ such that for all states $\rvs \in \gS$ and actions $\rva \in \gA$, $|r(\rvs, \rva)| \le R_{\max}$.
\end{assumption}

\begin{assumption}[Bounded and Lipschitz Score Function]
\label{assump:score}
The policy score function is bounded and Lipschitz continuous. There exist constants $G_{\max} > 0$ and $M > 0$ such that for all $\vtheta, \vtheta_1, \vtheta_2 \in \R^n$ and $(\rvs, \rva) \in \gS \times \gA$:
\begin{enumerate}
    \item $\|\nabla_\theta \log \pi_\theta(\rva \mid \rvs)\| \le G_{\max}$,
    \item $\|\nabla_\theta \log \pi_{\theta}(\rva \mid \rvs)|_{\vtheta=\vtheta_1} - \nabla_\theta \log \pi_{\theta}(\rva \mid \rvs)|_{\vtheta=\vtheta_2}\| \le M \|\vtheta_1 - \vtheta_2\|$.
\end{enumerate}
\end{assumption}

\begin{assumption}[Non-degenerate and Lipschitz Fisher Information Matrix]
\label{assump:fisher}
The exact Fisher Information Matrix $\mF_\rho(\vtheta)$ is strictly positive definite and Lipschitz continuous. There exist constants $\mu_F > 0$ and $L_F > 0$ such that for all $\vtheta, \vtheta_1, \vtheta_2 \in \R^n$:
\begin{enumerate}
    \item $\mF_\rho(\vtheta) \succeq \mu_F \mI_n$,
    \item $\|\mF_\rho(\vtheta_1) - \mF_\rho(\vtheta_2)\|_F \leq L_F \|\vtheta_1 - \vtheta_2\|$.
\end{enumerate}
\end{assumption}

\begin{assumption}[Transferred Compatible Function Approximation Error]
\label{assump:compatible_error}
For any $\vtheta \in \R^n$, the transferred compatible function approximation error satisfies:
\begin{equation*}
L_{\nu^{\star}}(\vw^{\theta}_{\star}; \vtheta) = \E_{(\rvs,\rva) \sim \nu^{\star}} \left[ \big( A^{\pi_{\theta}}(\rvs,\rva) - (1-\gamma) (\vw^{\theta}_{\star})^{\top} \nabla_{\theta}\log \pi_{\theta}(\rva \mid \rvs) \big)^2 \right] \leq \varepsilon_{\text{bias}},
\end{equation*}
where $\nu^{\star}(\rvs,\rva) = d^{\pi^{\star}}_{\rho}(\rvs) \cdot \pi^{\star}(\rva \mid \rvs)$ is the state-action distribution induced by an optimal policy $\pi^{\star}$, and $\vw^{\theta}_{\star} = \arg\min_{\vw} L_{\nu^{\pi_{\theta}}_{\rho}}(\vw; \vtheta)$ is the exact Natural Policy Gradient update direction at $\vtheta$.
\end{assumption}
This assumption bounds the approximation error of the compatible function under the optimal-policy distribution $\nu^\star$. The quantity $\varepsilon_{\mathrm{bias}}$ therefore characterizes the inherent function approximation error combined with the distribution shift bias induced by transferring the compatible approximation from the on-policy distribution $\nu^{\pi_\theta}_\rho$ to $\nu^\star$.

\begin{assumption}[Bounded Posterior Covariance]
\label{assump:covariance}
The fading memory schedule and observation noise mechanisms ensure the sequence of posterior covariance matrices remains uniformly positive definite and bounded. There exist constants $0 < \alpha \le \beta$ such that for all $i \ge 0$, $\alpha \mI_n \preceq \mP_i \preceq \beta \mI_n$.
\end{assumption}

Based on these assumptions, we introduce four technical lemmas that form the backbone of the convergence proofs. First, we outline the established properties of the policy gradient estimator, following Lemma B.1 in \citep{liu2020improved}.

\begin{lemma}[Properties of the Objective and Estimators]
\label{lem:pg_properties}
Under Assumptions \ref{assump:bounded_reward} and \ref{assump:score}, the exact normalized infinite-horizon objective $J(\vtheta) = \E_{\tau} [ \sum_{t=0}^{\infty} \gamma^t r(\rvs_t, \rva_t) ]$ satisfies the following properties for all $\vtheta \in \R^n$:
\begin{enumerate}
    \item \textbf{Bounded Gradients:} The exact policy gradient is strictly bounded:
    \begin{equation}
        \|\nabla_\theta J(\vtheta)\| \le \frac{G_{\max} R_{\max}}{(1-\gamma)^2}.
    \end{equation}
    \item \textbf{Smoothness:} The objective $J(\vtheta)$ is $L_J$-smooth, meaning the spectral norm of its Hessian satisfies $\|\nabla_{\theta}^2 J(\vtheta)\|_2 \le L_J$, with the constant:
    \begin{equation}
        L_J = \frac{M R_{\max}}{(1-\gamma)^2} + \frac{2 G_{\max}^2 R_{\max}}{(1-\gamma)^3}.
    \end{equation}
    \item \textbf{Unbiased Oracle:} Let $\hat{\vg}_i$ and $\hat{\mF}_i$ be the stochastic gradient estimator and empirical Fisher estimator, respectively, constructed from a mini-batch of $N$ transitions. These estimators are perfectly unbiased with respect to the exact normalized policy gradient and the exact Fisher Information Matrix. That is, the conditional expectations given the state at iteration $i-1$ satisfy:
    \begin{equation}
        \mathbb{E}_{i-1}[\hat{\vg}_i] = \nabla_\theta J(\vtheta_{i-1}), \quad \mathbb{E}_{i-1}[\hat{\mF}_i] = \mF_\rho(\vtheta_{i-1}).
    \end{equation}
\end{enumerate}
\end{lemma}

\begin{proof}
    See Appendix \autoref{subapp:lemma1} for the detailed proof.
\end{proof}

\begin{lemma}[Variance of the Mini-Batch Estimators]
\label{lem:minibatch_variance}
Let $\hat{\vg}_i = \frac{1}{N (1 - \gamma)}\sum_{j=1}^N \nabla_\theta \log \pi_{\theta_{i-1}} (\rva_{i,j} \mid \rvs_{i,j}) \hat{A}_{i,j}$ and $\hat{\mF}_i = \frac{1}{N}\sum_{j=1}^N \nabla_\theta \log \pi_{\theta_{i-1}}(\rva_{i,j} \mid \rvs_{i,j}) \nabla_\theta \log \pi_{\theta_{i-1}}(\rva_{i,j} \mid \rvs_{i,j})^\top$ be the empirical estimators constructed from $N$ independent transitions. Under Assumptions \ref{assump:bounded_reward} and \ref{assump:score}, and assuming the theoretical advantages are strictly bounded by $|A(\rvs, \rva)| \le \frac{R_{\max}}{1-\gamma}$, their variance is uniformly bounded:
\begin{subequations}
\begin{align}
    \E_{i-1}\left[\|\hat{\vg}_i - \nabla J(\vtheta_{i-1})\|^2\right] &\leq \frac{\sigma_{PG}^2}{N}, \label{eq:lem_var_g} \\
    \E_{i-1}\left[\|\hat{\mF}_i - \mF_\rho(\vtheta_{i-1})\|_F^2\right] &\leq \frac{\sigma_F^2}{N}, \label{eq:lem_var_f}
\end{align}
\end{subequations}
where $\sigma_{PG}^2 = \frac{G_{\max}^2 R_{\max}^2}{(1-\gamma)^2}$ and $\sigma_F^2 = G_{\max}^4$.
\end{lemma}

\begin{proof}
    See Appendix \autoref{subapp:lemma2} for the detailed proof.
\end{proof}

Next, we establish a foundational lemma that bridges the native Kalman filtering objects to the gradients of the policy objective. This lemma proves that the raw KPG parameter update constructs an unbiased, preconditioned estimator of the policy gradient, allowing us to bound its variance directly.

\begin{lemma}[Properties of the KPG Update Step]
\label{lem:kpg_step}
Let $\vtheta_i - \vtheta_{i-1} = \mK_i \tilde{\rve}_i$ be the parameter update step computed by Algorithm \ref{alg:kpg} with innovation scaling $\kappa_i$, measurement noise covariance $\mR_i = \frac{1}{N} \mI_N$, and observation matrices $\mH_i, \rve_i$ defined in \autoref{eq:kpg_measurements}. The KPG update step inherently constructs a preconditioned policy gradient such that:
\begin{equation}
\label{eq:lem_kpg_step_identity}
    \mK_i \tilde{\rve}_i = \kappa_i \mP_i \hat{\vg}_i,
\end{equation}
where $\hat{\vg}_i$ is the empirical mini-batch gradient. Consequently, under Assumptions \ref{assump:bounded_reward} and \ref{assump:score}, the KPG step satisfies:
\begin{subequations}
\begin{align}
    \E_{i-1}\left[ \frac{1}{\kappa_i} \mP_i^{-1} \mK_i \tilde{\rve}_i \right] &= \nabla J(\vtheta_{i-1}), \label{eq:lem_kpg_expectation} \\
    \E_{i-1}\left[ \left\| \frac{1}{\kappa_i} \mP_i^{-1} \mK_i \tilde{\rve}_i - \nabla J(\vtheta_{i-1}) \right\|^2 \right] &\leq \frac{\sigma_{PG}^2}{N}. \label{eq:lem_kpg_variance}
\end{align}
\end{subequations}
\end{lemma}

\begin{proof}
    See Appendix \autoref{subapp:lemma3} for the detailed proof.
\end{proof}



Finally, to prove that KPG achieves global optimality, we must bound the tracking error of the implicit preconditioner. Applying the Woodbury matrix identity to the KPG posterior covariance updates the precision matrix as $\mP_i^{-1} = (1-\lambda_i)\mP_{i-1}^{-1} + \hat{\mF}_i$. By scaling this relation, it maps to a tracking matrix $\bar{\mF}_i = (1-\beta_i)\bar{\mF}_{i-1} + \beta_i \hat{\mF}_i$. The following lemma bounds the error of this moving average.

\begin{lemma}[Average Tracking Error of the Normalized KPG Precision]
\label{lem:unrolled_fisher_error}
Assume the KPG fading memory factor is a constant $\lambda \in (0, 1)$. Define the scaled precision matrix as $\tilde{\mP}_i^{-1} = \lambda \mP_i^{-1}$, which algebraically satisfies $\tilde{\mP}_i^{-1} = (1-\lambda)\tilde{\mP}_{i-1}^{-1} + \lambda \hat{\mF}_i$. Let the parameter update follow $\vtheta_i - \vtheta_{i-1} = \bar{\eta} \vw^i$ with an effective learning rate $\bar{\eta}$, where $\vw^i = \tilde{\mP}_i \hat{\vg}_i$. Under Assumptions \ref{assump:score} and \ref{assump:fisher}, the time-averaged expected tracking error over $\gI$ iterations is bounded by:
\begin{equation}
    \frac{1}{\gI} \sum_{i=1}^\gI \E\left[\|\tilde{\mP}_i^{-1} - \mF_\rho(\vtheta_{i-1})\|_F^2\right] \leq \frac{2 \E\left[\|\tilde{\mP}_0^{-1} - \mF_\rho(\vtheta_0)\|_F^2\right]}{\gI \lambda} + \frac{4 L_F^2 \bar{\eta}^2}{\lambda^2} \left( \frac{1}{\gI} \sum_{i=1}^\gI \E\left[\|\vw^i\|^2\right] \right) + \frac{2 \lambda \sigma_F^2}{N}.
\end{equation}
\end{lemma}

\begin{proof}
    See Appendix \autoref{subapp:lemma4} for the detailed proof.
\end{proof}

\subsection{Stationary Convergence}
\label{subsec:stationary_convergence}

Before establishing global optimality, we must first verify that KPG reliably navigates to a critical point of the objective $J$. Intuitively, the following theorem demonstrates that by carefully tuning the learning rate against the covariance bounds, KPG reliably climbs the objective landscape to reach an $\varepsilon$-stationary point at a standard $\gO(1/\varepsilon^2)$ sample complexity rate.

\begin{theorem}[Stationary Convergence of KPG]
\label{thm:kpg_stationary}
Suppose Assumptions \ref{assump:bounded_reward}, \ref{assump:score}, and \ref{assump:covariance} hold. Let $\{\vtheta_i\}_{i=1}^\gI$ be the sequence of parameters generated by KPG according to the update $\vtheta_i = \vtheta_{i-1} + \mK_i \tilde{\rve}_i$, utilizing a constant innovation scaling factor $\kappa_i \equiv \kappa > 0$. Assume the covariance matrix satisfies $0 < \alpha \mI_n \preceq \mP_i \preceq \beta \mI_n$.

If the learning rate $\kappa$ is chosen sufficiently small such that $\varphi = \frac{\kappa \alpha}{2} - L_J \kappa^2 \beta^2 > 0$, and we define $\psi = \frac{\kappa \beta}{2} + L_J \kappa^2 \beta^2$, then the average squared norm of the gradient is bounded by:
\begin{equation}
    \frac{1}{\gI} \sum_{i=1}^{\gI} \E\left[\|\nabla J(\vtheta_{i-1})\|^2\right] \leq \frac{J(\vtheta^*) - J(\vtheta_0)}{\varphi \gI} + \frac{\psi \sigma_{PG}^2}{\varphi N}.
\end{equation}
Consequently, setting the time horizon to $\gI = \gO(\varepsilon^{-1})$ and the mini-batch size to $N = \gO(\varepsilon^{-1})$ ensures that the average squared gradient norm is strictly bounded by $\gO(\varepsilon)$.
\end{theorem}

\begin{proof}
We leverage the objective's smoothness to bound the expected one-step improvement. By decomposing the KPG parameter update into an expected preconditioned gradient and a zero-mean noise term, we can bound the variance and telescope the progress over $\gI$ steps to bound the average gradient norm.

We begin by analyzing the trajectory of the parameters driven by the native KPG update $\vtheta_i - \vtheta_{i-1} = \mK_i \tilde{\rve}_i$. By the $L_J$-smoothness of the objective $J$ established in Lemma \ref{lem:pg_properties}, we can bound the objective improvement at step $i$:

\begin{equation}
\label{eq:smoothness_base}
    J(\vtheta_i) \geq J(\vtheta_{i-1}) + \nabla J(\vtheta_{i-1})^\top (\mK_i \tilde{\rve}_i) - \frac{L_J}{2} \|\mK_i \tilde{\rve}_i\|^2.
\end{equation}
By Lemma \ref{lem:kpg_step} (Properties of the KPG Update Step), we can algebraically rewrite the raw parameter step as $\mK_i \tilde{\rve}_i = \kappa \mP_i \hat{\vg}_i$, where $\hat{\vg}_i$ is the empirical mini-batch policy gradient. We decompose this empirical gradient into its true expectation and zero-mean noise: $\hat{\vg}_i = \nabla J(\vtheta_{i-1}) + (\hat{\vg}_i - \nabla J(\vtheta_{i-1}))$.

Substituting this decomposition into the inner product term of \autoref{eq:smoothness_base} and applying the matrix inequality $\va^\top \mP_i \vb \geq -\frac{1}{2} \va^\top \mP_i \va - \frac{1}{2} \vb^\top \mP_i \vb$ yields:
\begin{align}
    \nabla J(\vtheta_{i-1})^\top (\mK_i \tilde{\rve}_i) &= \kappa \nabla J(\vtheta_{i-1})^\top \mP_i \nabla J(\vtheta_{i-1}) + \kappa \nabla J(\vtheta_{i-1})^\top \mP_i (\hat{\vg}_i - \nabla J(\vtheta_{i-1})) \nonumber \\
    &\geq \frac{\kappa}{2} \nabla J(\vtheta_{i-1})^\top \mP_t \nabla J(\vtheta_{i-1}) - \frac{\kappa}{2} \|\hat{\vg}_i - \nabla J(\vtheta_{i-1})\|_{P_i}^2. \label{eq:inner_product_bound}
\end{align}
Similarly, we bound the quadratic penalty term by substituting $\mK_i \tilde{\rve}_i = \kappa \mP_i \hat{\vg}_i$ and applying the relaxation $\|\mP_i (\va+\vb)\|^2 \leq 2\|\mP_i \va\|^2 + 2\|\mP_i \vb\|^2$:
\begin{align}
    -\frac{L_J}{2} \|\mK_i \tilde{\rve}_i\|^2 &= -\frac{L_J \kappa^2}{2} \|\mP_i ( \nabla J(\vtheta_{i-1}) + (\hat{\vg}_i - \nabla J(\vtheta_{i-1})))\|^2 \nonumber \\
    &\geq - L_J \kappa^2 \|\mP_i \nabla J(\vtheta_{i-1})\|^2 - L_J \kappa^2 \|\mP_i (\hat{\vg}_i - \nabla J(\vtheta_{i-1}))\|^2. \label{eq:penalty_bound}
\end{align}
Substituting the bounds from \autoref{eq:inner_product_bound} and \autoref{eq:penalty_bound} back into the smoothness inequality \autoref{eq:smoothness_base}:
\begin{align*}
    J(\vtheta_i) &\geq J(\vtheta_{i-1}) + \frac{\kappa}{2} \nabla J(\vtheta_{i-1})^\top \mP_t \nabla J(\vtheta_{i-1}) - \frac{\kappa}{2} \|\hat{\vg}_i - \nabla J(\vtheta_{i-1})\|_{P_i}^2 \nonumber \\
    &\quad - L_J \kappa^2 \|\mP_i \nabla J(\vtheta_{i-1})\|^2 - L_J \kappa^2 \|\mP_i (\hat{\vg}_i - \nabla J(\vtheta_{i-1}))\|^2.
\end{align*}
We now apply the deterministic bounds on the covariance matrix, $\alpha \mI_n \preceq \mP_i \preceq \beta \mI_n$, which implies $\alpha \|\vx\|^2 \leq \vx^\top \mP_i \vx \leq \beta \|\vx\|$, and $\|\mP_i \vx\|^2 \leq \beta^2 \|\vx\|^2$:
\begin{align}
    J(\vtheta_i) &\geq J(\vtheta_{i-1}) + \left(\frac{\kappa \alpha}{2} - L_J \kappa^2 \beta^2\right) \|\nabla J(\vtheta_{i-1})\|^2 \nonumber \\
    &\quad - \left(\frac{\kappa \beta}{2} + L_J \kappa^2 \beta^2\right) \|\hat{\vg}_i - \nabla J(\vtheta_{i-1})\|^2. \label{eq:smoothness_expanded}
\end{align}
Substituting our defined constants $\varphi$ and $\psi$ into \autoref{eq:smoothness_expanded}, and taking the expectation $\E_{i-1}[\cdot]$ conditioned on the history up to $i-1$:
\begin{equation*}
    \E_{i-1}[J(\vtheta_i)] \geq J(\vtheta_{i-1}) + \varphi \|\nabla J(\vtheta_{i-1})\|^2 - \psi \E_{i-1}\left[\|\hat{\vg}_i - \nabla J(\vtheta_{i-1})\|^2\right].
\end{equation*}
By Lemma \ref{lem:kpg_step} and Lemma \ref{lem:minibatch_variance}, the variance of the gradient estimator is bounded by $\frac{\sigma_{PG}^2}{N}$. Substituting this bound yields:
\begin{equation}
\label{eq:step_improvement}
    \E_{i-1}[J(\vtheta_i)] \geq J(\vtheta_{i-1}) + \varphi \|\nabla J(\vtheta_{i-1})\|^2 - \frac{\psi \sigma_{PG}^2}{N}.
\end{equation}
Taking the total expectation of \autoref{eq:step_improvement}, summing over $i = 1, \ldots, \gI$, and dividing by $\varphi \gI$ isolates the average squared gradient:
\begin{equation*}
    \frac{1}{\gI} \sum_{i=1}^\gI \E\left[\|\nabla J(\vtheta_{i-1})\|^2\right] \leq \frac{J(\vtheta_\gI) - J(\vtheta_0)}{\varphi \gI} + \frac{\psi \sigma_{PG}^2}{\varphi N}.
\end{equation*}
Because the return $J$ is globally upper-bounded by an optimal return $J(\vtheta^*)$, we replace $J(\vtheta_\gI)$ with $J(\vtheta^*)$ to arrive at the final bound.

Evaluating this bound with the specified hyperparameters: setting $\gI = \gO(\varepsilon^{-1})$ scales the first term by $\gO(\varepsilon)$, and setting $N = \gO(\varepsilon^{-1})$ scales the variance term by $\gO(\varepsilon)$. As both terms are $\gO(\varepsilon)$ or strictly smaller, the entire average squared gradient is bounded by $\gO(\varepsilon)$, yielding a total sample complexity of $\gO(\varepsilon^{-2})$, completing the proof.
\end{proof}

\subsection{Global Convergence}
\label{subsec:global}

Having established that KPG converges to a stationary point, we now analyze its global optimality. We utilize a general global convergence framework for policy gradient methods (Proposition \ref{prop:global_convergence}), which bounds the optimality gap against an optimal policy $\pi^\star$.

\begin{proposition}[Global Convergence Framework \citep{liu2020improved}]
\label{prop:global_convergence}
We adopt the convergence framework established by \citet{liu2020improved}. Suppose Assumptions \ref{assump:bounded_reward} through \ref{assump:covariance} hold. Let $\{\vtheta_i\}_{i=1}^\gI$ be generated by an update of the form $\vtheta_i = \vtheta_{i-1} + \eta \vw^i$. Let $\vw_\star^i = \mF_\rho^{-1}(\vtheta_{i-1})\nabla J(\vtheta_{i-1})$ be the exact natural policy gradient direction. Under standard regularity conditions, the optimality gap is bounded by:
\begin{equation}
    J(\pi^\star) - \frac{1}{\gI}\sum_{i=1}^{\gI}J(\vtheta_{i-1}) \le \frac{\sqrt{\varepsilon_{\text{bias}}}}{1-\gamma} + \frac{1}{\eta \gI} \E_{\rvs\sim d^{\pi^{\star}}_\rho} [D_{\mathrm{KL}}(\rvs)] + \frac{M\eta}{2 \gI}\sum_{i=1}^{\gI}\|\vw^i\|^2 + \frac{G_{\max}}{\gI}\sum_{i=1}^{\gI} \|\vw^i-\vw_\star^i\|,
\end{equation}
\end{proposition}
where $D_{\mathrm{KL}}(\rvs)$ denotes $\mathrm{KL}(\pi^\star(\cdot|\rvs)\,\|\,\pi_{\theta_0}(\cdot|\rvs))$.

To satisfy this framework, we must demonstrate that the implicit KPG update direction remains sufficiently aligned with the exact Natural Policy Gradient direction. In words, the following theorem establishes that as long as the underlying function approximation is sufficiently expressive, KPG achieves globally optimal performance without explicit matrix inversions.

\begin{theorem}[Global Convergence of KPG]
\label{thm:kpg_global}
Suppose Assumptions \ref{assump:bounded_reward} through \ref{assump:compatible_error} hold. Let $\{\vtheta_i\}_{i=1}^\gI$ be the sequence generated by KPG following the update $\vtheta_i = \vtheta_{i-1} + \mK_i \tilde{\rve}_i$, utilizing a constant learning rate $\eta > 0$, batch size $N$. Assume the posterior covariance matrix is bounded such that $0 < \alpha \mI_n \preceq \mP_i \preceq \beta \mI_n$. 

For any desired precision $\varepsilon > 0$, choosing the hyperparameters as:
\begin{equation}
    N = \gO\!\left(\frac{1}{\varepsilon^2}\right),\qquad \gI = \gO\!\left(\frac{1}{\varepsilon}\right)
\end{equation}
yields the global optimality gap:
\begin{equation}
    J(\pi^\star) - \frac{1}{\gI}\sum_{i=1}^{\gI}J(\vtheta_{i-1}) \le \frac{\sqrt{\varepsilon_{\text{bias}}}}{1-\gamma} + \gO(\varepsilon),
\end{equation}
where $\pi^\star$ is an optimal policy. The total sample complexity across all iterations is natively $N \times \gI = \gO\!\left(\varepsilon^{-3}\right)$.
\end{theorem}

\begin{proof}
The proof proceeds by mapping the native KPG update to an approximate Natural Policy Gradient step. We bound the expected squared norm of the update and the tracking mismatch of the implicit preconditioner. This allows us to safely invoke the global convergence framework and characterize the sample complexity.

By Lemma \ref{lem:kpg_step}, the native KPG parameter step can be algebraically restructured as $\vtheta_i = \vtheta_{i-1} + \kappa \mP_i \hat{\vg}_i$. To match the Fisher information scale correctly, we define the normalized KPG precision matrix as $\tilde{\mP}_i^{-1} = \lambda \mP_i^{-1}$. Consequently, we define the normalized update direction as $\vw^i = \tilde{\mP}_i \hat{\vg}_i = \frac{1}{\lambda} \mP_i \hat{\vg}_i$. 

Substituting this into the update rule gives $\vtheta_i = \vtheta_{i-1} + \bar{\eta} \vw^i$, where the effective learning rate is $\bar{\eta} = \kappa \lambda$. We define the ideal Natural Policy Gradient direction at the same step as $\vw_\star^i = \mF_\rho^{-1}(\vtheta_{i-1})\nabla J(\vtheta_{i-1})$. To apply the Global Convergence framework (Proposition \ref{prop:global_convergence}) using step size $\bar{\eta}$, we must bound the average expected update norm $\frac{1}{\gI}\sum_{i=1}^{\gI}\E\|\vw^i\|^2$ and the direction mismatch $\frac{1}{\gI}\sum_{i=1}^{\gI}\E\|\vw^i-\vw_\star^i\|$.

\paragraph{Bounding the Parameter Update Norm.}
Given $\mP_i \preceq \beta \mI_n$, we have $\tilde{\mP}_i = \frac{1}{\lambda}\mP_i \preceq \frac{\beta}{\lambda} \mI_n$. Let $\bar{\beta} = \frac{\beta}{\lambda}$. We bound the squared norm of the normalized direction:
\begin{equation}
    \frac{1}{\gI}\sum_{i=1}^{\gI}\E\|\vw^i\|^2 = \frac{1}{\gI}\sum_{i=1}^{\gI}\E\|\tilde{\mP}_i \hat{\vg}_i\|^2 \le \bar{\beta}^2 \left( \frac{2}{\gI}\sum_{i=1}^\gI \E\|\nabla J(\vtheta_{i-1})\|^2 + \frac{2}{\gI}\sum_{i=1}^\gI \E\|\hat{\vg}_i - \nabla J(\vtheta_{i-1})\|^2 \right).
\end{equation}
By Lemma \ref{lem:minibatch_variance}, the variance term is bounded by $2\bar{\beta}^2 \sigma_{PG}^2 / N$. Given $\gI = \gO(\varepsilon^{-1})$ and $N = \gO(\varepsilon^{-2})$, Theorem \ref{thm:kpg_stationary} ensures that the average squared gradient norm is bounded by $\gO(\varepsilon)$. Consequently, the variance term scales as $\gO(\varepsilon^2)$, and the total average update norm is strictly bounded by $\gO(\varepsilon)$.

\paragraph{Bounding the Direction Mismatch.}
We decompose the mismatch between the normalized KPG direction and the exact NPG direction using the triangle inequality:

\begin{equation}
\begin{aligned}
    \frac{1}{\gI}\sum_{i=1}^{\gI}\E\|\vw^i-\vw_\star^i\| &= \frac{1}{\gI}\sum_{i=1}^{\gI}\E\|\tilde{\mP}_i \hat{\vg}_i - \mF_\rho^{-1}(\vtheta_{i-1})\nabla J(\vtheta_{i-1})\| 
    \\
    &\le 
    \underbrace{
    \frac{\bar{\beta}}{\gI}\sum_{i=1}^\gI \E\|\hat{\vg}_i - \nabla J(\vtheta_{i-1})\| 
    }_{\textcircled{1}}
    \\
    &\quad + 
    \underbrace{
    \frac{1}{\gI}\sum_{i=1}^\gI \E\|\tilde{\mP}_i \nabla J(\vtheta_{i-1}) - \mF_\rho^{-1}(\vtheta_{i-1})\nabla J(\vtheta_{i-1})\|
    }_{\textcircled{2}}.
\end{aligned}
\label{eq:mismatch_direction}
\end{equation}
We bound each term independently:
1. \textbf{Online Variance:} By Jensen's inequality ($\E\|\mX\| \le \sqrt{\E\|\mX\|^2}$) and Lemma \ref{lem:minibatch_variance}, term $\textcircled{1}$ in \autoref{eq:mismatch_direction} is bounded by $\bar{\beta} \sqrt{\sigma_{PG}^2 / N}$. With $N = \gO(\varepsilon^{-2})$, this yields $\gO(\varepsilon)$.
2. \textbf{Preconditioner Tracking Error:} To evaluate term $\textcircled{2}$ in \autoref{eq:mismatch_direction}, we utilize the matrix inverse identity $\mA^{-1} - \mB^{-1} = \mA^{-1}(\mB - \mA)\mB^{-1}$. Because the spectral norm is upper-bounded by the Frobenius norm, we isolate the error between the normalized KPG precision and the true Fisher matrix:

\begin{align*}
    \|\tilde{\mP}_i \nabla J - \mF_\rho^{-1} \nabla J\|_2 &\le \|\tilde{\mP}_i\|_2 \|\mF_\rho - \tilde{\mP}_i^{-1}\|_2 \|\mF_\rho^{-1}\|_2 \|\nabla J\|_2 \nonumber \\
    &\le \frac{\bar{\beta}}{\mu_F} \|\tilde{\mP}_i^{-1} - \mF_\rho\|_F \|\nabla J\|. \label{eq:inverse_identity}
\end{align*}
To bound the time-averaged expectation of this product without enforcing a worst-case constant on the policy gradient, we employ the Cauchy-Schwarz inequality over time and probability ($\langle \mX, \mY \rangle \le \sqrt{\langle \mX, \mX \rangle \langle \mY, \mY \rangle}$):
\begin{equation*}
    \frac{1}{\gI}\sum_{i=1}^\gI \E \left[ \|\tilde{\mP}_i^{-1} - \mF_\rho\|_F \|\nabla J\| \right] \le \sqrt{ \frac{1}{\gI}\sum_{i=1}^\gI \E \|\tilde{\mP}_i^{-1} - \mF_\rho\|_F^2 } \times \sqrt{ \frac{1}{\gI}\sum_{i=1}^\gI \E \|\nabla J\|^2 }. \label{eq:cauchy_schwarz}
\end{equation*}
By Theorem \ref{thm:kpg_stationary}, the squared gradient average is $\le \gO(\varepsilon)$. By Lemma \ref{lem:unrolled_fisher_error}, the average tracking error $\frac{1}{\gI}\sum \E \|\tilde{\mP}_i^{-1} - \mF_\rho\|_F^2$ is bounded by $\gO(1/\gI) + \gO(\frac{1}{\gI}\sum \E\|\vw^i\|^2) + \gO(1/N)$. Given our parameter bounds, this error reduces to $\gO(\varepsilon) + \gO(\varepsilon) + \gO(\varepsilon^2) = \gO(\varepsilon)$. Multiplying the square roots yields $\sqrt{\gO(\varepsilon)} \times \sqrt{\gO(\varepsilon)} = \gO(\varepsilon)$. 

Thus, the total direction mismatch $\frac{1}{\gI}\sum \E\|\vw^i-\vw_\star^i\| \le \gO(\varepsilon)$.

\paragraph{Final Step: Global Convergence Assembly.}
Applying Proposition \ref{prop:global_convergence} using the effective learning rate $\bar{\eta}$ and our derived bounds:
\begin{equation}
    J(\pi^\star) - \frac{1}{\gI}\sum_{i=1}^{\gI} J(\vtheta_{i-1}) \le \frac{\sqrt{\varepsilon_{\text{bias}}}}{1-\gamma} + \underbrace{\frac{M \bar{\eta}}{2 \gI}\sum_{i=1}^{\gI}\|\vw^i\|^2}_{\le \gO(\varepsilon)} + \underbrace{G_{\max} \frac{1}{\gI}\sum_{i=1}^{\gI}\|\vw^i-\vw_\star^i\|}_{\le \gO(\varepsilon)} + \underbrace{\frac{1}{\bar{\eta} \gI} \E_{\rvs\sim d^{\pi^{\star}}_\rho} [D_{\mathrm{KL}}(\rvs)]}_{\le \gO(\varepsilon)}.
\end{equation}
Because the time horizon is set to $\gI = \gO(\varepsilon^{-1})$, the KL divergence penalty intrinsically scales as $\gO(\varepsilon)$. Summing these components yields the desired performance bound of $\gO(\varepsilon)$ beyond the approximation bias, with a total sample complexity of $\gO(\varepsilon^{-3})$.
\end{proof}

This theorem formally guarantees that, despite operating strictly through recursive observation updates, the Kalman Policy Gradient behaves as a globally convergent second-order method. While Theorem \ref{thm:kpg_stationary} ensures the algorithm efficiently navigates the optimization landscape to find critical points, Theorem \ref{thm:kpg_global} strengthens this result by showing that, assuming sufficient representation capacity ($\varepsilon_{bias}$), KPG achieves a return arbitrarily close to the globally optimal policy $\pi^\star$. By scaling the batch size and time horizon proportionally, KPG drives both the stochastic variance and the recursive tracking error to zero, effectively recovering exact natural gradient dynamics.


\subsection{Stability and Bias–Variance Trade-off in Preconditioner Estimation}
\label{subsec:trade_off}

While the stationary and global convergence properties of KPG asymptotically match those of standard NPG, their behavior in highly stochastic environments differs significantly due to how they construct their local preconditioners. In exact NPG, the empirical Fisher matrix $\hat{\mF}_i$ is computed from scratch at every iteration using a single mini-batch of size $N$. This memoryless approach incurs zero tracking bias but exposes the optimization step to the maximum possible sampling variance. Conversely, KPG operates as a recursive state estimator. By updating the precision matrix through an exponential moving average (EMA) weighted by $\lambda$, KPG inherently suppresses this variance. However, because the true underlying Fisher matrix $\mF_\rho(\vtheta_{i-1})$ drifts as the policy parameters update, this recursive memory introduces a tracking bias.

We formalize this fundamental bias-variance trade-off by comparing the asymptotic tracking errors of both methods, directly building upon Lemma \ref{lem:minibatch_variance} and Lemma \ref{lem:unrolled_fisher_error}.

\begin{corollary}[Preconditioner Bias-Variance Trade-off]
\label{cor:bias_variance}
Let $\mathcal{E}_{\mathrm{NPG}}$ and $\mathcal{E}_{\mathrm{KPG}}$ denote the asymptotic time-averaged tracking errors of the exact NPG preconditioner and the normalized KPG preconditioner ($\tilde{\mP}_i^{-1}$), respectively. As the number of iterations $\gI \to \infty$, the initialization errors dissipate, yielding the following upper bounds:
\begin{align*}
\mathcal{E}_{\mathrm{NPG}} &= \limsup_{\gI \to \infty} \frac{1}{\gI} \sum_{i=1}^\gI \E\left[|\hat{\mF}_i - \mF_\rho(\vtheta_{i-1})|_F^2\right] \le \frac{\sigma_F^2}{N}, \\
\mathcal{E}_{\mathrm{KPG}} &= \limsup_{\gI \to \infty} \frac{1}{\gI} \sum_{i=1}^\gI \E\left[|\tilde{\mP}_i^{-1} - \mF_\rho(\vtheta_{i-1})|_F^2\right] \le \underbrace{\frac{2\lambda \sigma_F^2}{N}}_{\text{Suppressed Variance}} + \underbrace{\frac{4 L_F^2 \bar{\eta}^2}{\lambda^2} \bar{W}}_{\text{Tracking Bias}},
\end{align*}
where $\bar{W} = \limsup_{\gI \to \infty} \frac{1}{\gI} \sum_{i=1}^\gI \E[|\vw^i|^2]$ is the asymptotic average squared norm of the parameter update directions. Consequently, for a fading memory factor $\lambda \in (0, 1/2)$, the KPG preconditioner achieves strictly lower theoretical tracking error than exact NPG ($\mathcal{E}_{\mathrm{KPG}} < \mathcal{E}_{\mathrm{NPG}}$) whenever the training regime satisfies:
\begin{equation}
N  < \frac{(1 - 2\lambda) \sigma_F^2 \lambda^2}{4 L_F^2 \bar{\eta}^2 \bar{W}}.
\end{equation}
\end{corollary}

This corollary provides the mathematical foundation for KPG's empirical stability. In deep reinforcement learning, environment stochasticity and complex policy architectures frequently cause the score function variance $\sigma_F^2$ to become massive. By scaling the variance term by $2\lambda$, KPG physically decouples the preconditioner's stability from the raw batch size. It successfully trades an uncontrollable source of instability (environment variance) for a controllable one (parameter tracking bias, governed by the effective learning rate $\bar{\eta}$).

This reduction in variance directly translates to a reduced data requirement. We can formalize this advantage by evaluating the minimum batch size necessary to guarantee a specific preconditioner accuracy.

\begin{proposition}[Effective Batch Size for Target Precision]
\label{prop:effective_batch_size}
Let $\varepsilon > 0$ be a target upper bound on the preconditioner tracking error. To guarantee an asymptotic error $\mathcal{E}_{\mathrm{NPG}} \le \varepsilon$, the exact NPG requires a minimum mini-batch size of:
\begin{equation}
N_{\mathrm{NPG}}(\varepsilon) = \frac{\sigma_F^2}{\varepsilon}.
\end{equation}
In contrast, assuming the effective learning rate $\bar{\eta}$ is chosen such that KPG's asymptotic tracking bias satisfies $\mathcal{B}_{\mathrm{KPG}} := \frac{4 L_F^2 \bar{\eta}^2}{\lambda^2} \bar{W} < \varepsilon$, the KPG algorithm achieves the same target error $\varepsilon$ with a minimum mini-batch size of:
\begin{equation}
N_{\mathrm{KPG}}(\varepsilon) = \frac{2\lambda \sigma_F^2}{\varepsilon - \mathcal{B}_{\mathrm{KPG}}}.
\end{equation}
Consequently, KPG is strictly more sample-efficient ($N_{\mathrm{KPG}}(\varepsilon) < N_{\mathrm{NPG}}(\varepsilon)$) for reaching the target precision whenever the tracking bias satisfies $\mathcal{B}_{\mathrm{KPG}} < (1 - 2\lambda)\varepsilon$.
\end{proposition}

The bias-variance trade-off and the effective batch size analysis are two complementary perspectives of the same underlying phenomenon. Because NPG relies on unbiased, zero-memory estimation, it is heavily data-hungry; reducing its estimation error demands a proportional, often computationally intractable, increase in physical batch size $N$, a fact that is discussed in \citep{kunstner2019limitations}. By leveraging temporal averaging through Kalman-like recursion, KPG requires a far smaller physical batch size to achieve the same structural accuracy.



\section{Experiments and Discussion}
\label{sec:experiments}

\subsection{Visual Comparison of Policy Updates}
\label{subsec:visual}


To build intuition for the behavior of KPG relative to natural policy gradient and vanilla policy gradient methods, we consider a low-dimensional setting, as an illustrative example, in which the natural gradient can be obtained in a closed-form expression \citep{sun2026randomized}.
This allows us to visualize and compare the update directions produced by analytical and empirical NPG and Vanilla PG methods. Specifically, we use a single-step continuous-action bandit with a Gaussian policy:
\begin{equation}
    \pi_\theta(\ra) = \gN(\ra \mid \mu, \sigma;\ \theta_1, \theta_2), \qquad \mu = \theta_1, \quad \log\sigma = \theta_2,
\end{equation}
parameterized by its mean and log-standard deviation. The reward function is $r(\ra) = -(\ra - \ra^\star)^2 + \epsilon$, with fixed target action $\ra^\star = 0.5$ and Gaussian noise $\epsilon \sim \gN(0,1)$. We subtract the batch mean as a baseline to form the advantage estimate $A_j^{\pi_\theta} = r(\ra_j) - \bar r$. For each $(\theta_1,\theta_2)$ under evaluation, we sample a single batch of $N=100$ actions and reuse it for KPG, analytical and empirical NPG, as well as Vanilla PG.
%
%
In this setting, the Fisher information matrix has a closed-form inverse (see \autoref{app:toy} for the full derivation). This makes it possible to compute exact natural gradients (\textbf{Analytical-NPG}). We further compare KPG against \textbf{Empirical-NPG}, which replaces the true Fisher with its batch estimate, 
$\hat \mF_{\theta} = \frac{1}{N}\sum_j \nabla\log\pi_\theta(\ra_j)\nabla\log\pi_\theta(\ra_j)^\top$. We also include \textbf{Vanilla PG} to directly illustrate how different preconditioners reorient the Vanilla policy gradient. Finally, the KPG update direction is obtained after a 5-step warm-up via $\mK_i \tilde{\rve}_i$, with hyperparameters $\gamma = 0.99$, $\kappa = 1.0$, $\lambda = 5\times10^{-5}$.

\begin{figure*}[t]
\centerline{\includegraphics[width=0.7\textwidth]{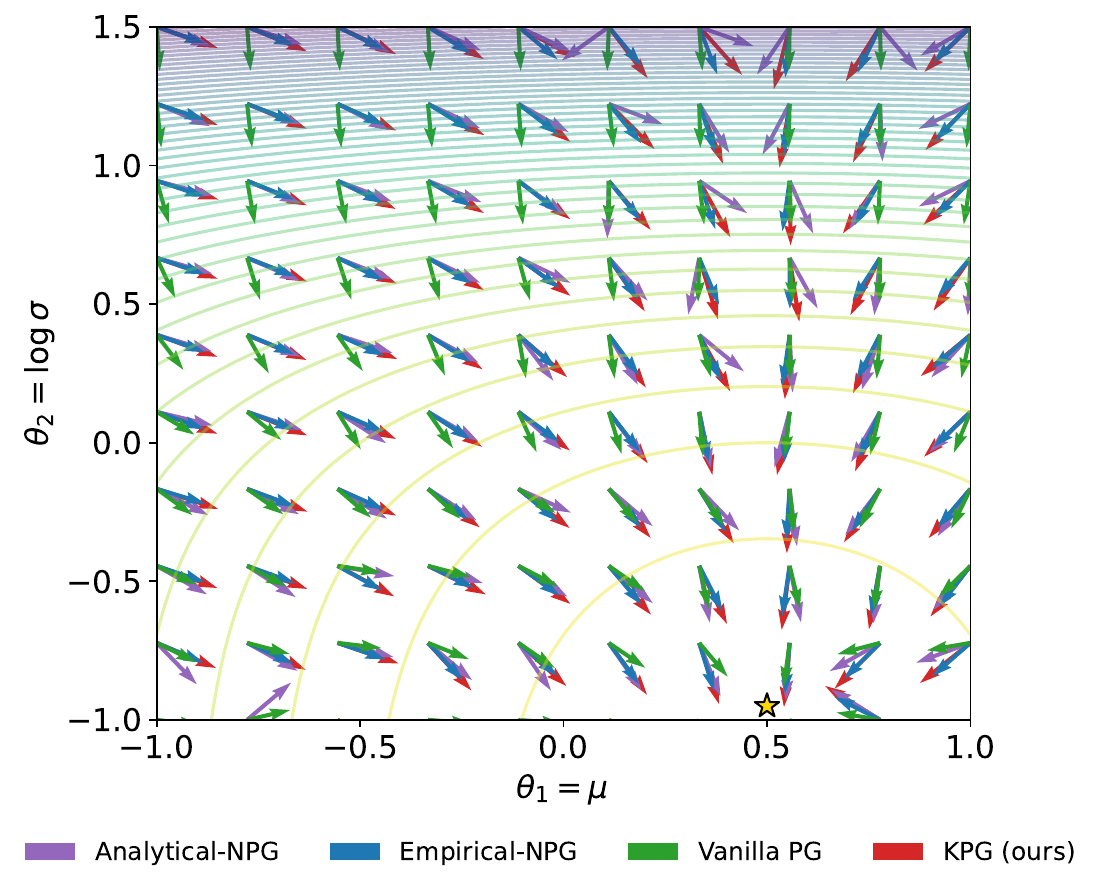}}
\caption{\textbf{Visual Comparison of Policy Update Directions.} We show update directions for Vanilla PG, Analytical-NPG, Empirical-NPG, and our KPG algorithm on a one-step continuous-action bandit with a Gaussian policy. 
The gold star shows the optimal parameter values. Arrow lengths are rescaled for visual clarity and do not reflect relative step magnitudes. KPG's update directions closely follow the curvature-aware Analytical-NPG and Empirical-NPG directions compared to Vanilla PG.}
\label{fig:toy}
\end{figure*}

\autoref{fig:toy} compares KPG, our proposed update method, with other policy update directions. As shown, the Vanilla PG direction follows the steepest ascent in the Euclidean parameter space and is therefore orthogonal to the contour lines. Because it operates directly in the $(\mu,\log\sigma)$ parameterization and does not account for the underlying geometry of the policy manifold, its update directions are tilted away from the optimum point (gold star). In contrast, natural policy gradient estimators incorporate curvature information through the Fisher metric and, therefore, produce update directions that are consistently oriented toward the optimum. Notably, across the entire parameter region shown, KPG directions are visually indistinguishable from those of both Analytical-NPG and Empirical-NPG, despite requiring neither explicit Fisher matrix construction nor matrix inversion. This indicates that KPG effectively captures the local geometry of the policy space through its recursive mechanism.

\subsection{Experimental Setup}
\label{subsec:setup}

\paragraph{Environments.}
We evaluate KPG on eight continuous-control benchmarks from the MuJoCo physics simulator
\citep{todorov2012mujoco}: \texttt{Ant-v4} ($\gS \subseteq \R^{111}$, $\gA \subseteq \R^{8}$),
\texttt{HalfCheetah-v4} ($\gS \subseteq \R^{17}$, $\gA \subseteq \R^{6}$),
\texttt{Hopper-v4} ($\gS \subseteq \R^{11}$, $\gA \subseteq \R^{3}$),
\texttt{Humanoid-v4} ($\gS \subseteq \R^{376}$, $\gA \subseteq \R^{17}$),
\texttt{HumanoidStandup-v4} ($\gS \subseteq \R^{376}$, $\gA \subseteq \R^{17}$),
\texttt{InvertedDoublePendulum-v4} ($\gS \subseteq \R^{11}$, $\gA \subseteq \R^{1}$),
\texttt{Reacher-v4} ($\gS \subseteq \R^{11}$, $\gA \subseteq \R^{2}$), and
\texttt{Walker2d-v4} ($\gS \subseteq \R^{17}$, $\gA \subseteq \R^{6}$). 
These tasks were selected to cover a wide spectrum of state–action dimensionalities and dynamical complexities, ranging from simple, low-dimensional control problems to high-dimensional, highly actuated locomotion and balance tasks. This diversity enables us to evaluate whether KPG’s curvature-aware preconditioning continues to provide benefits as the dimensionality and complexity of the policy parameter space increase.

\paragraph{Baselines.}
We compare KPG against four baselines that span the accuracy–efficiency spectrum of natural gradient approximations. \textbf{TRPO} \citep{schulman2015trust} computes an approximate natural gradient direction using conjugate gradient iterations with Fisher-vector products under an explicit KL-divergence trust region, and serves as our near-exact natural gradient reference. \textbf{PPO} \citep{schulman2017proximal} avoids second-order curvature altogether, instead enforcing an implicit trust region via a clipped surrogate objective, and represents a widely used first-order baseline. \textbf{K-FAC} \citep{martens2015optimizing}, adapted to the actor-critic setting following \citet{wu2017scalable}, approximates the Fisher matrix using a block-diagonal Kronecker-factored structure, enabling efficient inversion at the cost of ignoring cross-block curvature. Diagonal Fisher, abbreviated as \textbf{Diag-Fisher}, \citep{kakade2001natural} preconditions the gradient using only the diagonal of the empirical Fisher matrix, providing the simplest and most computationally efficient curvature approximation considered. Together, these baselines position KPG relative to both near-exact and structured natural gradient methods, as well as a purely first-order approach.

\paragraph{Implementation Details.}

All methods share the same MDP configuration, including a discount factor of $\gamma = 0.99$, the same MLP policy architecture with two hidden layers of $64$ units each and \texttt{tanh} activation function, and a separately parameterized value function baseline $V_\phi$ with an identical architecture. This standardization ensures a fair comparison between the optimization methods.
The value function is trained using Generalized Advantage Estimation (GAE) \citep{schulman2015high} with $\lambda_{\mathrm{GAE}} = 0.95$.
For optimizing the value function, we consider both \emph{Adam} and \emph{SGD} as part of the hyperparameter search space, and select the optimizer and its hyperparameters based on validation performance.
In this regard, we sweep the learning rate over $[1\times10^{-4}, 5\times10^{-4}]$ for Adam and $[1\times10^{-3}, 5\times10^{-3}]$ for SGD, and the number of training epochs over $[5, 10]$. The best-performing configuration is reported for each method.
For our proposed \textbf{KPG} algorithm, we sweep the batch size $N \in [64, 2048]$, the innovation scaling factor $\kappa \in [0.01, 1.0]$, and the fading-memory factor $\lambda \in [5\times10^{-5}, 5\times10^{-3}]$. Among all swept configurations, we select the one achieving the best performance with an efficient implementation, while the measurement noise scalar is fixed to $R = 1/N$ as required by the KPG--NPG equivalence established in Theorem \ref{thm:kpg_npg_equivalence}.
For baseline methods, we adopt the hyperparameters reported in their respective papers to achieve the best performance: for \textbf{TRPO}, we set the KL-divergence constraint $\delta_{\mathrm{KL}} = 0.01$, with $10$ conjugate gradient (CG) iterations, a CG damping coefficient of $0.1$, and a rollouts of $256$ steps collected from each of $16$ parallel environments; for \textbf{PPO}, we use a clipping coefficient of $0.2$, the \emph{Adam} optimizer with a learning rate of $3\times10^{-4}$, a rollout size of $2048$ for each $5$ parallel environments, $10$ training epochs, a value loss coefficient of $0.5$, and $10$ minibatches per update; for \textbf{K-FAC} and \textbf{Diag-Fisher}, we use learning rates of $0.01$ and $0.05$, respectively, with a rollout size of $256$ for each $32$ parallel environments (see \autoref{app:hyperparameters} for more details).
Each method is trained for $5\mathrm{M}$ environment steps per task on $8$ tasks from MuJoCo, all results are averaged over $5$ independent random seeds, and all experiments are conducted on an NVIDIA A100 GPU platform.

\subsection{Main Results}
\label{subsec:results}

\begin{figure*}[t]
\centerline{\includegraphics[width=\textwidth]{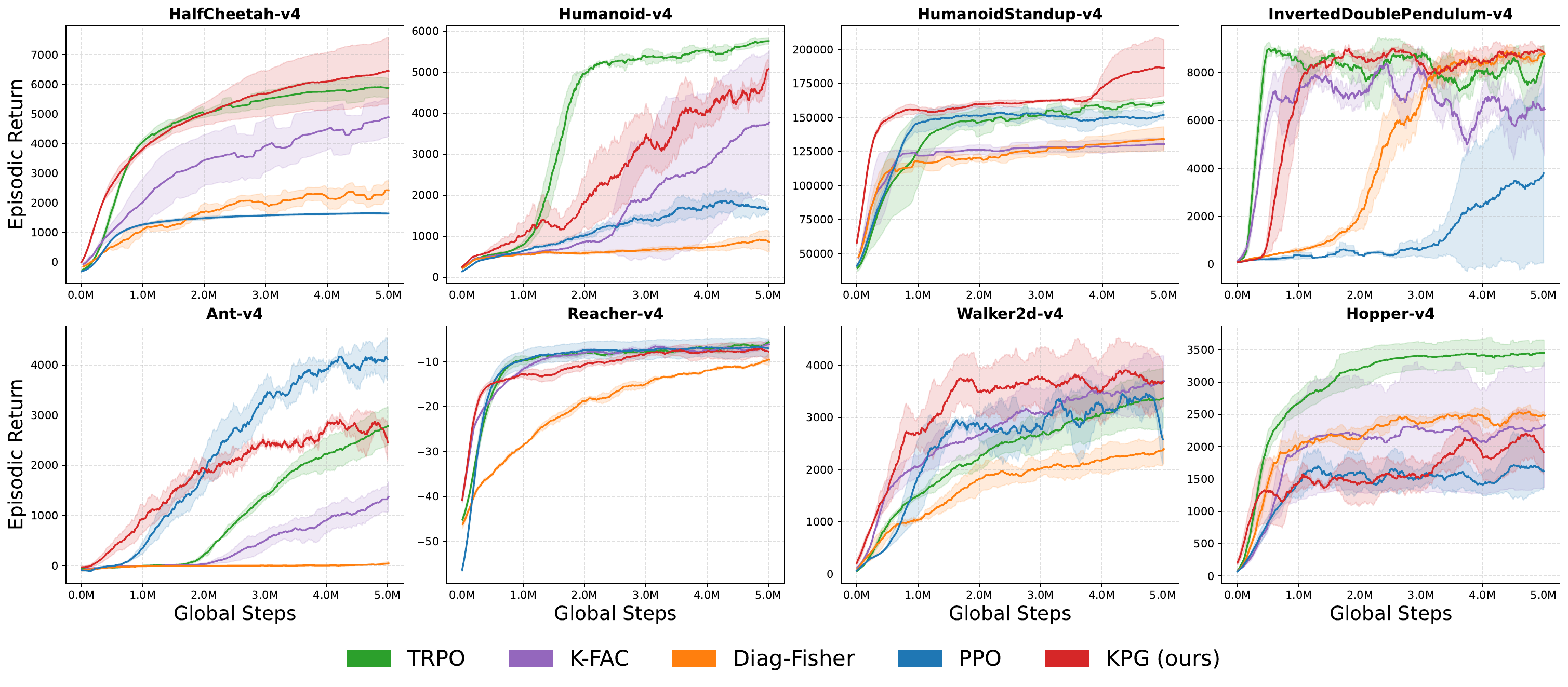}}
\caption{\textbf{Episodic return on MuJoCo continuous control benchmarks.} Learning curves for KPG (ours) against four baselines — TRPO, K-FAC, Diag-Fisher, and PPO — across eight MuJoCo-v4 tasks, each using an MLP policy trained for 5M environment steps. KPG achieves competitive or superior asymptotic performance on the majority of tasks, with notable gains on HumanoidStandup-v4 and Walker2d-v4. Shaded regions indicate one standard deviation across 5 independent random seeds.}
\label{fig:mujoco}
\end{figure*}

\begin{table*}
\centering
\resizebox{\textwidth}{!}{%
\begin{tabular}{r|c|c|c|c|c}
\toprule
\textbf{Environment} & \textbf{TRPO} & \textbf{K-FAC} & \textbf{Diag-Fisher} & \textbf{PPO} & \textbf{KPG (ours)} \\ \midrule
\textbf{Ant} & $2488.27_{\pm 359.39}$ & $1116.00_{\pm 260.12}$ & $16.00_{\pm 10.58}$ & $\mathbf{4052.21_{\pm 263.38}}$ & $2762.62 _{\pm 211.07}$ \\
\textbf{Hopper} & $\mathbf{3422.60 _{\pm 208.62}}$ & $2240.53 _{\pm 913.82}$ & $2448.82 _{\pm 71.74}$ & $1601.42 _{\pm 339.80}$ & $2010.99 _{\pm 387.88}$ \\
\textbf{Reacher} & $\mathbf{-6.64 _{\pm 0.52}}$ & $-7.08 _{\pm 0.53}$ & $-10.98 _{\pm 0.32}$ & $-6.93 _{\pm 2.11}$ & $-7.59 _{\pm 1.73}$ \\
\textbf{Walker2d} & $3244.75 _{\pm 496.11}$ & $3553.72 _{\pm 477.01}$ & $2280.05 _{\pm 262.92}$ & $3245.25 _{\pm 209.49}$ & $\mathbf{3747.50 _{\pm 592.88}}$ \\
\textbf{Humanoid} & $\mathbf{5603.84 _{\pm 106.44}}$ & $3382.34 _{\pm 1719.98}$ & $822.98 _{\pm 148.47}$ & $1758.35 _{\pm 248.03}$ & $4437.65 _{\pm 264.91}$ \\
\textbf{HalfCheetah} & $5832.54 _{\pm 359.80}$ & $4581.05 _{\pm 657.00}$ & $2246.35 _{\pm 306.61}$ & $1638.91 _{\pm 28.50}$ & $\mathbf{6267.48 _{\pm 1048.96}}$ \\
\textbf{HumanoidStandup} & $158914.29 _{\pm 3183.08}$ & $129531.26 _{\pm 4504.69}$ & $132511.16 _{\pm 7588.00}$ & $150188.47 _{\pm 4649.95}$ & $\mathbf{182202.26 _{\pm 18784.12}}$ \\
\textbf{InvertedDoublePendulum} & $8041.11 _{\pm 701.12}$ & $6477.91 _{\pm 928.32}$ & $8625.47 _{\pm 163.83}$ & $3161.49 _{\pm 3158.90}$ & $\mathbf{8744.36 _{\pm 372.35}}$ \\
\bottomrule
\end{tabular}
}
\caption{Final episodic return on MuJoCo continuous control benchmarks. Mean performance for KPG (ours) against four baselines — TRPO, K-FAC, Diag-Fisher, and PPO — across eight MuJoCo-v4 tasks, each using an MLP policy trained for 5M environment steps. KPG achieves competitive or superior performance on the majority of tasks, with notable gains on HalfCheetah-v4 and HumanoidStandup-v4. Bold denotes the highest mean return per environment, reported as mean $\pm$ standard deviation across seeds.}
\label{tab:mujoco}
\end{table*}

The empirical results presented in \autoref{tab:mujoco} and \autoref{fig:mujoco} demonstrate that KPG consistently achieves competitive, and frequently superior, performance relative to established policy optimization methods in the MuJoCo continuous control tasks. Notably, KPG attains the highest mean episodic return on four of the eight benchmark environments---\texttt{HalfCheetah}, \texttt{Walker2d}, \texttt{HumanoidStandup}, and \texttt{InvertedDoublePendulum}---often by a substantial margin compared to TRPO (e.g., $6267.48$ vs.\ $5832.54$ on \texttt{HalfCheetah}, and $182202.26$ vs.\ $158914.29$ on \texttt{HumanoidStandup}). 
Furthermore, the learning curves in \autoref{fig:mujoco} show that KPG converges considerably faster during the early stages of training than both first- and second-order policy optimization methods across most benchmarks. This behavior suggests that KPG more effectively captures local curvature information and consequently generates update directions that are better aligned with the geometry of the policy manifold than those produced by baselines.

\subsection{Time Analysis}
\label{subsec:time}

\begin{table*}
\resizebox{\textwidth}{!}{%
\centering
\begin{tabular}{r|c|c|c}
\toprule
\multirow{2}{*}{\textbf{Algorithm}} & \textbf{Low-Dimensional} & \textbf{Medium-Dimensional} & \textbf{High-Dimensional} \\
& \texttt{(InvertedDoublePendulum-v4)} & \texttt{(HalfCheetah-v4)} & \texttt{(Humanoid-v4)} \\ \midrule
\textbf{PPO} & $5.32 \pm 0.84$ ms & $14.99 \pm 1.23$ ms & $31.05 \pm 2.68$ ms \\
\textbf{Diag-Fisher} & $8.75 \pm 0.78$ ms & $29.98 \pm 1.50$ ms & $81.27 \pm 1.63$ ms \\
\textbf{K-FAC} & $28.24 \pm 0.79$ ms & $56.26 \pm 2.44$ ms & $108.64 \pm 3.03$ ms \\
\textbf{TRPO} & $57.28 \pm 1.88$ ms & $162.38 \pm 0.87$ ms & $253.54 \pm 2.80$ ms \\
\textbf{KPG (ours)} & $69.73 \pm 2.13$ ms & $156.89 \pm 1.27$ ms & $236.29 \pm 1.61$ ms \\
\bottomrule
\end{tabular}
}
\caption{\textbf{Wall-clock runtime per policy optimization iteration.} We report the average per-iteration runtime for three continuous control MuJoCo tasks across low, medium, and high state-action dimensionalities. Values are reported in milliseconds (ms) $\pm$ standard deviation.}
\label{tab:time}
\end{table*}

To assess the practical computational cost of KPG relative to the baselines, we measure the
average wall-clock runtime per policy optimization iteration across three representative
environments spanning low- ($\texttt{InvertedDoublePendulum-v4}$), medium- ($\texttt{HalfCheetah-v4}$), and high-dimensional ($\texttt{Humanoid-v4}$)
policy parameterizations. All methods are run on identical hardware (NVIDIA A100 GPU) with the
hyperparameters reported in \autoref{tab:hyper}. Results are reported in \autoref{tab:time}.
As expected, PPO is the fastest method across all three settings, since it entirely avoids curvature estimation and relies solely on a clipped first-order surrogate objective. Diag-Fisher incurs a modest overhead over PPO, which reflects the low cost of estimating and inverting only the diagonal of the empirical Fisher matrix. K-FAC is markedly more expensive due to the Kronecker-factored block decomposition and the corresponding per-layer matrix inversions, while
TRPO is the most expensive among the baselines on the low- and medium-dimensional tasks. This is because of the repeated Fisher-vector product evaluations required by its conjugate-gradient inner loop.
KPG's runtime is comparable to TRPO: it is moderately slower on the low-dimensional task (where the relative overhead of the recursive covariance update is largest relative to the small
problem size), but slightly faster than TRPO on both the medium- and high-dimensional tasks. In particular, KPG achieves this favorable
scaling without ever explicitly forming or inverting an $n \times n$ Fisher matrix, in contrast to
exact NPG, which would be computationally intractable at these parameter dimensionalities.

\subsection{Sensitivity Analysis}
\label{subsec:sensitivity}

\begin{figure*}[t]
\centerline{\includegraphics[width=1.0\textwidth]{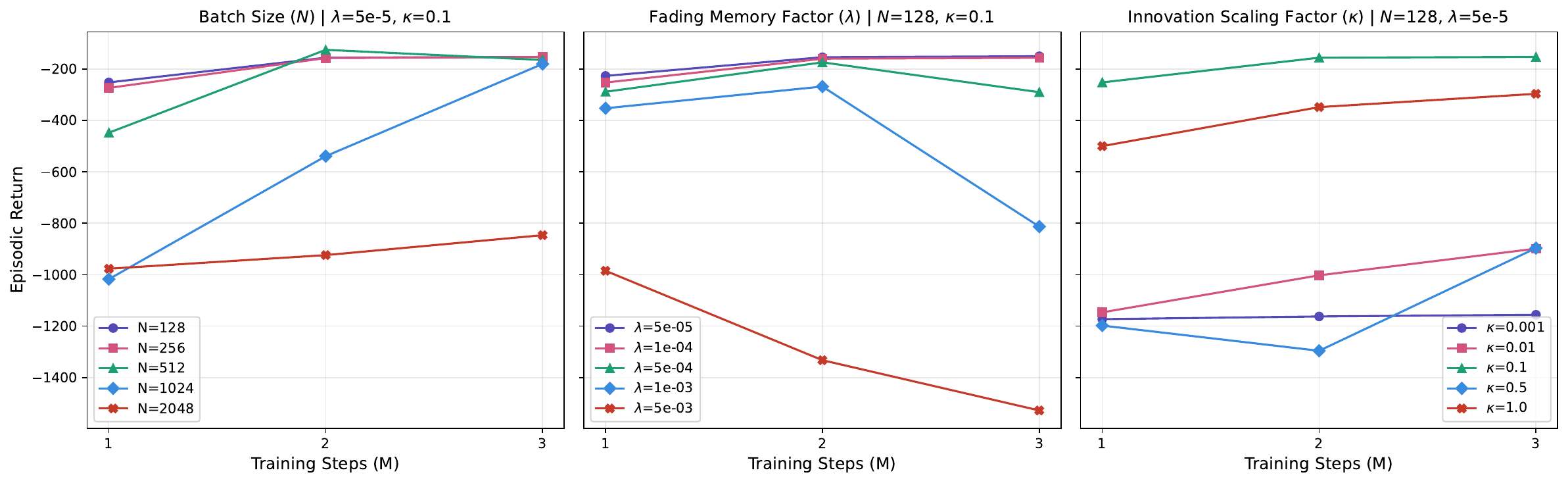}}
\caption{\textbf{Ablation study of the KPG algorithm.} The plots depict episodic return of the \texttt{Pendulum-v1} environment over $1M$, $2M$, and $3M$ training steps. The leftmost panel analyzes the impact of the \emph{batch size} ($N \in \{128, 256, 512, 1024, 2048\}$) while maintaining fixed parameters of $\lambda=5\times10^{-5}$ and $k=0.1$. The center panel evaluates the algorithm's sensitivity to the \emph{fading memory factor} ($\lambda \in \{5\times10^{-5}, 1\times10^{-4}, 5\times10^{-4}, 1\times10^{-3}, 5\times10^{-3}\}$), utilizing a baseline of $N=128$ and $\kappa=0.1$. Finally, the rightmost panel illustrates the effect of the \emph{innovation scaling factor} ($\kappa \in \{0.001, 0.01, 0.1, 0.5, 1.0\}$) while holding $N=128$ and $\lambda=5\times10^{-5}$ constant.}
\label{fig:ablation}
\end{figure*}

We study the sensitivity of KPG to its three core hyperparameters -- the mini-batch size ($N$),
the fading memory factor ($\lambda$), and the innovation scaling factor ($\kappa$) -- on the
\texttt{Pendulum-v1} environment, training for 1M, 2M, and 3M steps; and varying one hyperparameter at a time
while keeping the others fixed. Results are shown in \autoref{fig:ablation}.

\paragraph{Batch size.} 
The leftmost panel of \autoref{fig:ablation} shows that, within this
training budget, smaller mini-batches are preferable. $N \in \{128, 256, 512\}$ all converge
rapidly to a near-optimal return of approximately $-150$ within 2M steps. In contrast, the larger batch sizes start substantially worse, and either converge much more slowly ($N=1024$, improving from $-1000$ to
$-180$ only by 3M steps) or fail to converge within the training steps ($N=2048$, plateauing around $-850$ to $-900$ throughout training).

\paragraph{Fading memory factor.} 

The center panel evaluates sensitivity to $\lambda$, which
controls how aggressively KPG discounts past curvature information. The two smallest values,
$\lambda \in \{5\times10^{-5}, 1\times10^{-4}\}$, yield the best and most stable performance. Both configurations converge smoothly to returns of approximately $-150$ within 2M steps and maintain this performance thereafter.
$\lambda = 5\times10^{-4}$ initially exhibits comparable progress, but its performance declines after 2M steps, eventually falling to approximately $-290$. 
The two largest fading factors lead to substantially poorer performance. Specifically,
$\lambda = 1\times10^{-3}$ initially improves, but its performance declines markedly during the later stages of training, reaching approximately
$-810$ by 3M steps.
Meanwhile, $\lambda = 5\times10^{-3}$ exhibits a consistent decline throughout training, with the return decreasing to approximately $-1530$ by 3M steps -- markedly worse than its starting
point. 

\paragraph{Innovation scaling factor.} 

The rightmost panel examines $\kappa$, which plays the role
of the effective learning rate in KPG. 
$\kappa = 0.1$ is the best setting, which converges rapidly to approximately $-150$ within 2M steps and remains stable thereafter. All other settings underperform substantially within the
training steps. The smallest value, $\kappa = 0.001$, essentially stalls, remaining flat around
$-1170$ throughout training. This indicates that the update steps are too conservative to
make meaningful progress. $\kappa = 0.01$ improves only gradually, reaching approximately $-900$ by
3M steps. The larger values $\kappa = 0.5$ and $\kappa = 1.0$ also fail to match $\kappa=0.1$:
$\kappa = 1.0$ improves steadily but plateaus around $-300$, while $\kappa = 0.5$ is noisy and
non-monotonic, dipping to almost $-1290$ at 2M steps before recovering to $-900$ at
3M steps. This reflects that the update steps are overly aggressive, which causes instability during policy optimization.

\section{Conclusion}
\label{sec:conclusion}

We introduced Kalman Policy Gradient (KPG), to our knowledge the first policy gradient algorithm
that formulates policy optimization as a recursive state estimation problem solved through Kalman
filtering.
We showed that, with an appropriate choice of filter matrices and parameters, the resulting Kalman update recovers the online natural policy gradient update rule (Theorem~\ref{thm:kpg_npg_equivalence}).
From a theoretical standpoint, we established that KPG converges to an $\varepsilon$-stationary point with sample complexity $\gO(\varepsilon^{-2})$, matching standard guarantees of PG and NPG (Theorem~\ref{thm:kpg_stationary}). Moreover, under standard regularity and function-approximation assumptions, KPG achieves global convergence with sample complexity $\gO(\varepsilon^{-3})$, matching NPG and
improving vanilla PG by one order of magnitude (Theorem~\ref{thm:kpg_global}).
Empirically, across eight MuJoCo continuous-control benchmarks, KPG matched or outperformed TRPO, PPO, K-FAC, and Diagonal Fisher on the majority of tasks. The largest improvements were observed in the highest-dimensional and longest-horizon environments, where curvature-aware updates are particularly valuable yet expensive to obtain using conventional second-order methods.
More broadly, our results suggest that the connection between recursive Bayesian filtering and natural gradient optimization \citep{ollivier2018online},
previously studied primarily in supervised learning, extends naturally to policy optimization in reinforcement learning. Beyond the specific algorithm proposed here, this perspective opens several promising directions for future research: extensions to off-policy learning and shared actor--critic architectures;
as well as the development of structured, sparse, or low-rank covariance matrix approximation to further improve scalability for very high-dimensional policy classes, such as transformer-based policies.


\section*{Acknowledgment}
\label{sec:acknowledgment}
Hossein Abdi acknowledges funding from the Dean’s Doctoral Scholarship awarded by the Department of Computer Science, The University of Manchester.






\newpage

\appendix

\section{Lemma Proofs}
\label{app:proofs}

\subsection{Proof of Lemma \ref{lem:pg_properties}}
\label{subapp:lemma1}

\begin{proof}
We prove each of the three properties sequentially. Let $R(\tau) = \sum_{h=0}^\infty \gamma^h r_h$ denote the discounted return of a trajectory $\tau$. Based on the trajectory formulation of the policy gradient, the analytical gradient of the normalized objective is $\nabla_\theta J(\vtheta) = \E_{\tau} [ g(\tau \mid \vtheta) ]$, where $g(\tau \mid \vtheta) = \sum_{h=0}^\infty \left( \sum_{t=0}^h \nabla_\theta \log \pi_\theta(\rva_t \mid \rvs_t) \right) \gamma^h r_h$.

\textbf{Part 1: Bounded Gradients.} \\
We bound the norm of the gradient by pulling the norm inside the expectation and applying the triangle inequality. By utilizing Assumption \ref{assump:bounded_reward} ($|r| \le R_{\max}$) and Assumption \ref{assump:score} ($\|\nabla_\theta \log \pi_\theta\| \le G_{\max}$):
\begin{align*}
    \|\nabla_\theta J(\vtheta)\| &\le \mathbb{E}_{\tau} \left[ \sum_{h=0}^{\infty} \sum_{t=0}^{h} \|\nabla_{\theta}\log \pi_{\theta}(\rva_t \mid \rvs_t)\| \gamma^h |r_h| \right] \\
    &\le \sum_{h=0}^{\infty} (h+1) G_{\max} \gamma^h R_{\max} \\
    &= G_{\max} R_{\max} \sum_{h=0}^{\infty} (h+1) \gamma^h.
\end{align*}
Using the standard algebraic identity for the sum of an arithmetic-geometric sequence, $\sum_{h=0}^{\infty} (h+1) \gamma^h = \frac{1}{(1-\gamma)^2}$. Substituting this yields $\|\nabla_\theta J(\vtheta)\| \le \frac{G_{\max} R_{\max}}{(1-\gamma)^2}$.

\textbf{Part 2: Smoothness.} \\
To establish $L_J$-smoothness, we bound the spectral norm of the Hessian matrix $\nabla_{\theta}^2 J(\vtheta)$. Taking the derivative of the trajectory-based gradient using the log-derivative trick yields two distinct components:
\begin{align*}
    \nabla_{\theta}^2 J(\vtheta) &= \int_{\tau} \nabla_\theta \left( p(\tau \mid \vtheta) g(\tau \mid \vtheta) \right) d\tau \\
    &= \left( \mathbb{E}_{\tau}\left[\nabla_{\theta} g(\tau \mid \vtheta)\right] + \mathbb{E}_{\tau}\left[g(\tau \mid \vtheta) \nabla_{\theta}\log p(\tau \mid \vtheta)^\top \right] \right).
\end{align*}

We bound the first term using the Lipschitz score function condition (Assumption \ref{assump:score}, $\|\nabla_\theta^2 \log \pi_\theta\|_2 \le M$):
\begin{align*}
    \|\mathbb{E}_{\tau}[\nabla_{\theta} g(\tau \mid \vtheta)]\|_2 &\le \mathbb{E}_{\tau} \left[ \sum_{h=0}^{\infty} \left( \sum_{t=0}^{h} \|\nabla_{\theta}^2\log \pi_{\theta}(\rva_t \mid \rvs_t)\|_2 \right) \gamma^h |r_h| \right] \\
    &\le \sum_{h=0}^{\infty} (h+1) M \gamma^h R_{\max} \le \frac{M R_{\max}}{(1-\gamma)^2}.
\end{align*}

For the second term, we leverage the Markov property. Future policy actions do not influence past rewards, meaning the cross-terms where $t' > h$ evaluate to zero under expectation. Bounding the remaining terms yields:
\begin{align*}
    \|\mathbb{E}_{\tau}\left[g(\tau \mid \vtheta) \nabla_{\theta}\log p(\tau \mid \vtheta)^\top \right]\|_2 &\le \sum_{h=0}^{\infty} (h+1)^2 G_{\max}^2 \gamma^h R_{\max}.
\end{align*}
Using the identity $\sum_{h=0}^{\infty} (h+1)^2 \gamma^h = \frac{1+\gamma}{(1-\gamma)^3} \le \frac{2}{(1-\gamma)^3}$, the second term is strictly bounded by $\frac{2 G_{\max}^2 R_{\max}}{(1-\gamma)^3}$. Applying the triangle inequality to sum both bounds establishes the $L_J$-smoothness constant.

\textbf{Part 3: Unbiased Oracle.} \\
This property is satisfied under the theoretical assumption that the mini-batch transitions are sampled via a generative model or restart distribution such that $\rvs_{i,j} \sim d_\rho^{\pi_{\theta_{i-1}}}$ and $\rva_{i,j} \sim \pi_{\theta_{i-1}}(\cdot \mid \rvs_{i,j})$, and that the advantage estimator is conditionally unbiased: $\E_{i-1}[\hat{A}_{i,j} \mid \rvs_{i,j}, \rva_{i,j}] = A^{\pi_{\theta_{i-1}}}(\rvs_{i,j}, \rva_{i,j})$. 
By the Law of Total Expectation, the expected value of a single gradient sample is:
\begin{align*}
    \E_{i-1}[\hat{\vg}_{i,j}] &= \E_{\rvs, \rva} \left[ \nabla_\theta \log \pi_{\theta_{i-1}}(\rva \mid \rvs) \E_{i-1}[\hat{A}_{i,j} \mid \rvs, \rva] \right] \\
    &= \E_{\rvs \sim d_\rho^{\pi}, \rva \sim \pi} \left[ \nabla_\theta \log \pi_{\theta_{i-1}}(\rva \mid \rvs) A^{\pi_{\theta_{i-1}}}(\rvs, \rva) \right] = (1-\gamma) \nabla_\theta J(\vtheta_{i-1}).
\end{align*}
Since the $N$ samples are drawn identically and independently, the sample mean $\hat{\vg}_i$ is strictly unbiased. The unbiasedness of the Fisher matrix estimator $\hat{\mF}_i$ follows by identical logic, utilizing the exact definition of the Riemannian metric tensor over the discounted state-visitation distribution.
\end{proof}

\subsection{Proof of Lemma \ref{lem:minibatch_variance}}
\label{subapp:lemma2}

\begin{proof}
For any random matrix or vector $\mX$, the variance is strictly bounded by its uncentered second moment: $\E[\|\mX - \E[\mX]\|^2] \leq \E[\|\mX\|^2]$. For a single sample transition $j$, we bound the policy gradient estimator by applying Assumption \ref{assump:score} ($\|\nabla_\theta \log \pi_\theta\| \le G_{\max}$) and the uniform advantage bound:
\begin{equation*}
    \|\hat{\vg}_{i,j}\|^2 = \|\nabla_\theta \log \pi_{\theta_{i-1}}(\rva_{i,j} \mid \rvs_{i,j})\|^2 |\hat{A}_{i,j}|^2 \leq G_{\max}^2 \left(\frac{R_{\max}}{1-\gamma}\right)^2 = \frac{G_{\max}^2 R_{\max}^2}{(1-\gamma)^2}.
\end{equation*}
Similarly, for the empirical Fisher matrix, the Frobenius norm of an outer product $\vv \vv^\top$ satisfies $\|\vv \vv^\top\|_F = \|\vv\|^2$. Applying this identity to the single-sample Fisher matrix $\hat{\mF}_{i,j}$:
\begin{equation*}
    \|\hat{\mF}_{i,j}\|_F^2 = \|\nabla_\theta \log \pi_{\theta_{i-1}}(\rva_{i,j} \mid \rvs_{i,j})\|^4 \leq G_{\max}^4.
\end{equation*}
Because the $N$ samples comprising the mini-batch are drawn independently conditioned on the current policy $\pi_{\theta_{i-1}}$, the expectation of the cross-correlation terms between distinct samples exactly vanishes. The variance of the sample mean estimators $\hat{\vg}_i$ and $\hat{\mF}_i$, therefore, reduces to the single-sample variance divided by the batch size $N$, completing the proof.
\end{proof}

\subsection{Proof of Lemma \ref{lem:kpg_step}}
\label{subapp:lemma3}

\begin{proof}
We begin by isolating the Kalman gain matrix $\mK_i = \mP_{i|i-1} \mH_i^\top (\mH_i \mP_{i|i-1} \mH_i^\top + \mR_i)^{-1}$. Post-multiplying by the inverted term and expanding yields $\mK_i \mR_i = (\mI_n - \mK_i \mH_i) \mP_{i|i-1} \mH_i^\top$. Substituting the KPG posterior covariance update $\mP_i = (\mI_n - \mK_i \mH_i) \mP_{i|i-1}$, we establish the algebraic identity $\mK_i = \mP_i \mH_i^\top \mR_i^{-1}$.

Applying this identity to the parameter update in \autoref{eq:lem_kpg_step_identity}, substituting the scaled innovation $\tilde{\rve}_i = \kappa_i \rve_i$, and using the observation noise $\mR_i = \frac{1}{N} \mI_N$, we have:
\begin{equation*}
    \mK_i \tilde{\rve}_i = \mP_i \mH_i^\top (N \mI_N) (\kappa_i \rve_i) = \kappa_i \mP_i (N \mH_i^\top \rve_i).
\end{equation*}
Based on the layout of $\mH_i$ and $\rve_i$ in \autoref{eq:kpg_measurements}, their inner product computes $\mH_i^\top \rve_i = \frac{1}{N} \hat{\vg}_i$. Thus, $N \mH_i^\top \rve_i = \hat{\vg}_i$, which completes the proof of \autoref{eq:lem_kpg_step_identity}: $\mK_i \tilde{\rve}_i = \kappa_i \mP_i \hat{\vg}_i$. By multiplying both sides by $\frac{1}{\kappa_i} \mP_i^{-1}$, we isolate the empirical gradient $\hat{\vg}_i$. The expectation (\autoref{eq:lem_kpg_expectation}) and variance bounds (\autoref{eq:lem_kpg_variance}) then follow directly by applying Lemma \ref{lem:minibatch_variance} to $\hat{\vg}_i$.
\end{proof}

\subsection{Proof of Lemma \ref{lem:unrolled_fisher_error}}
\label{subapp:lemma4}

\begin{proof}
First, we define the estimation error at step $i$ as $\Delta_i = \tilde{\mP}_i^{-1} - \mF_\rho(\vtheta_{i-1})$, and explicitly define the initial boundary error as $\Delta_0 = \tilde{\mP}_0^{-1} - \mF_\rho(\vtheta_0)$. Expanding the recursive update rule $\tilde{\mP}_i^{-1} = (1-\lambda)\tilde{\mP}_{i-1}^{-1} + \lambda \hat{\mF}_i$, we can strategically subtract the true Fisher matrix $\mF_\rho(\vtheta_{i-1})$. For $i \ge 2$, grouping the terms yields a previous error component, a parameter drift component, and an estimation noise component:
\begin{equation*}
    \Delta_i = (1 - \lambda) \Delta_{i-1} + (1 - \lambda) \left( \mF_\rho(\vtheta_{i-2}) - \mF_\rho(\vtheta_{i-1}) \right) + \lambda \left( \hat{\mF}_i - \mF_\rho(\vtheta_{i-1}) \right).
\end{equation*}

Crucially, for the initial step $i=1$, the parameter drift term evaluates exactly to zero:
\begin{equation*}
    \Delta_1 = (1-\lambda)\Delta_0 + \lambda(\hat{\mF}_1 - \mF_\rho(\vtheta_0)).
\end{equation*}

Next, we evaluate the squared Frobenius norm, $\|\cdot\|_F^2$, of both sides. Because the Frobenius norm is induced by an inner product (specifically, $\langle \mA, \mB \rangle_F = \text{Tr}(\mA^\top \mB)$), it allows us to expand the square of the sum cleanly and handle cross-terms under expectation. Let $\E_{i-1}[\cdot]$ denote the expectation conditioned on the trajectory up to step $i-1$. Conditioned on this history, the terms $\Delta_{i-1}$, $\mF_\rho(\vtheta_{i-2})$, and $\mF_\rho(\vtheta_{i-1})$ are entirely deterministic. The only random variable is the empirical Fisher matrix $\hat{\mF}_i$, which is an unbiased estimator: $\E_{i-1}[\hat{\mF}_i] = \mF_\rho(\vtheta_{i-1})$. Consequently, the cross-terms formed by the inner product between the deterministic components and the zero-mean noise $\lambda(\hat{\mF}_i - \mF_\rho(\vtheta_{i-1}))$ have an expectation of exactly zero and vanish. This leaves:
\begin{equation*}
\label{eq:delta_expansion}
    \E_{i-1}\left[\|\Delta_i\|_F^2\right] = \left\| (1 - \lambda) \Delta_{i-1} + (1 - \lambda) \left( \mF_\rho(\vtheta_{i-2}) - \mF_\rho(\vtheta_{i-1}) \right) \right\|_F^2 + \lambda^2 \E_{i-1}\left[\| \hat{\mF}_i - \mF_\rho(\vtheta_{i-1}) \|_F^2\right].
\end{equation*}

To bound the first term on the right-hand side, we want to separate the previous error $\Delta_{i-1}$ from the parameter drift $\mF_\rho(\vtheta_{i-2}) - \mF_\rho(\vtheta_{i-1})$. Crucially, we must preserve the contraction factor $(1-\lambda)$ strictly below 1 to ensure the error does not accumulate indefinitely. We apply Young's Inequality for matrices, $\|\mA+\mB\|_F^2 \leq (1+\alpha)\|\mA\|_F^2 + (1+1/\alpha)\|\mB\|_F^2$, letting $\mA = (1-\lambda)\Delta_{i-1}$ and $\mB = (1-\lambda)(\mF_\rho(\vtheta_{i-2}) - \mF_\rho(\vtheta_{i-1}))$. 

By parameterizing the inequality with $\alpha = \frac{\lambda}{2(1-\lambda)}$, we perfectly balance the contraction and the drift. For the error term $\mA$, the coefficient becomes $(1+\alpha)(1-\lambda)^2 = 1 - \frac{3\lambda}{2} + \frac{\lambda^2}{2}$, which is strictly bounded by $1 - \frac{\lambda}{2}$ since $\lambda \in (0, 1)$. For the drift term $\mB$, the coefficient becomes $(1+1/\alpha)(1-\lambda)^2 = \frac{2-\lambda}{\lambda}(1-\lambda)^2 \leq \frac{2}{\lambda}$. 

Applying these Young's inequality bounds, along with the Lipschitz continuity of the Fisher matrix (Assumption \ref{assump:fisher}) which guarantees $\|\mF_\rho(\vtheta_{i-2}) - \mF_\rho(\vtheta_{i-1})\|_F^2 \leq L_F^2 \|\vtheta_{i-1} - \vtheta_{i-2}\|^2$, we obtain the one-step inequality for $i \ge 2$:
\begin{equation*}
    \E_{i-1}\left[\|\Delta_i\|_F^2\right] \leq \left(1 - \frac{\lambda}{2}\right) \|\Delta_{i-1}\|_F^2 + \frac{2 L_F^2}{\lambda} \|\vtheta_{i-1} - \vtheta_{i-2}\|^2 + \lambda^2 \E_{i-1}\left[\| \hat{\mF}_i - \mF_\rho(\vtheta_{i-1}) \|_F^2\right].
\end{equation*}

Taking the full expectation, we substitute the parameter step length $\|\vtheta_{i-1} - \vtheta_{i-2}\|^2 = \bar{\eta}^2 \|\vw^{i-1}\|^2$. Furthermore, we bound the empirical Fisher variance using the relation $\E[\|\hat{\mF}_i - \mF_\rho(\vtheta_{i-1})\|_F^2] \leq \sigma_F^2 / N$. Summing the inequality from $i=1$ to $\gI$, the drift term only exists for $i \ge 2$, allowing exact re-indexing: $\sum_{i=2}^\gI \|\vw^{i-1}\|^2 = \sum_{j=1}^{\gI-1} \|\vw^j\|^2 \leq \sum_{i=1}^\gI \|\vw^i\|^2$. This yields the telescoping structure:
\begin{equation*}
    \sum_{i=1}^\gI \E\left[\|\Delta_i\|_F^2\right] \leq \sum_{i=1}^\gI \left(1 - \frac{\lambda}{2}\right) \E\left[\|\Delta_{i-1}\|_F^2\right] + \frac{2 L_F^2 \bar{\eta}^2}{\lambda} \sum_{i=1}^\gI \E\left[\|\vw^i\|^2\right] + \gI \lambda^2 \frac{\sigma_F^2}{N}.
\end{equation*}

We can separate the sums to isolate the boundary terms: $\sum_{i=1}^\gI \E[\|\Delta_i\|_F^2] = \E[\|\Delta_\gI\|_F^2] + \sum_{i=1}^{\gI-1} \E[\|\Delta_i\|_F^2]$. Subtracting $\sum_{i=1}^{\gI-1} \E\left[\|\Delta_i\|_F^2\right]$ from both sides leaves:
\begin{equation*}
    \E\left[\|\Delta_\gI\|_F^2\right] + \frac{\lambda}{2} \sum_{i=1}^{\gI-1} \E\left[\|\Delta_i\|_F^2\right] \leq \left(1-\frac{\lambda}{2}\right)\E\left[\|\Delta_0\|_F^2\right] + \frac{2 L_F^2 \bar{\eta}^2}{\lambda} \sum_{i=1}^\gI \E\left[\|\vw^i\|^2\right] + \gI \lambda^2 \frac{\sigma_F^2}{N}.
\end{equation*}

To form a complete summation from $i=1$ to $\gI$ on the left-hand side, we add $\frac{\lambda}{2} \E[\|\Delta_\gI\|_F^2]$ to the left. To maintain the inequality, we logically borrow this from the $\E[\|\Delta_\gI\|_F^2]$ term, leaving a positive remainder of $(1-\frac{\lambda}{2})\E[\|\Delta_\gI\|_F^2]$. Because this remainder is strictly positive, discarding it simply relaxes the inequality. Additionally, we safely upper-bound $(1-\frac{\lambda}{2})\E[\|\Delta_0\|_F^2]$ by $\E[\|\Delta_0\|_F^2]$. This gives:
\begin{equation*}
    \frac{\lambda}{2} \sum_{i=1}^\gI \E\left[\|\Delta_i\|_F^2\right] \leq \E\left[\|\Delta_0\|_F^2\right] + \frac{2 L_F^2 \bar{\eta}^2}{\lambda} \sum_{i=1}^\gI \E\left[\|\vw^i\|^2\right] + \gI \lambda^2 \frac{\sigma_F^2}{N}.
\end{equation*}

Finally, dividing the entire inequality by $\frac{\gI \lambda}{2}$ yields the exact time-averaged tracking error bound stated in the lemma.
\end{proof}


\section{Toy Example Derivations}
\label{app:toy}

In this section, we provide the detailed derivations of \emph{Vanilla PG}, \emph{Analytical-NPG}, and \emph{Empirical-NPG} used for the toy example in \autoref{subsec:visual}.

\paragraph{Policy parameterization.}
The policy is a univariate Gaussian over the scalar action $\ra$,
\begin{align*}
\pi(\ra) = \gN(\ra\mid\mu,\sigma) = \frac{1}{\sqrt{2\pi}\,\sigma}\exp\!\left[-\frac{(\ra-\mu)^2}{2\sigma^2}\right],
\end{align*}
parameterized by $\vtheta = (\theta_1,\theta_2)$ with $\theta_1 = \mu$ and $\theta_2 = \log\sigma$. The log-parameterization of the standard deviation ensures $\sigma = \exp(\theta_2) > 0$ is satisfied automatically for any $\theta_2 \in \mathbb{R}$, removing the need for constrained optimization. Under this parameterization,
\begin{align*}
\pi_{\theta}(\ra) = \frac{1}{\sqrt{2\pi}\exp(\theta_2)}\exp\!\left[-\frac{(\ra-\theta_1)^2}{2\exp(2\theta_2)}\right],
\end{align*}
with corresponding log-probability
\begin{align*}
\log \pi_{\vtheta}(\ra) = -\log\sqrt{2\pi} - \theta_2 - \frac{(\ra-\theta_1)^2}{2\exp(2\theta_2)}.
\end{align*}

\paragraph{Score function.}
Differentiating with respect to each parameter gives the score function (gradient of the log-likelihood),
\begin{equation*}
\nabla_{\theta}\log \pi_{\theta}(\ra) =
\begin{bmatrix}
   \dfrac{\ra-\theta_1}{\exp(2\theta_2)}  \\[1.2ex]
   -1 + \dfrac{(\ra-\theta_1)^2}{\exp(2\theta_2)}
\end{bmatrix}.
\end{equation*}

\paragraph{Vanilla policy gradient.}
Since the problem is single-step, the discount factor is $\gamma=0$, and the policy gradient reduces to the single-sample REINFORCE form weighted by the advantage $A^{\pi_{\theta}}$:
\begin{equation*}
\nabla_{\theta} J(\vtheta) = \E_{\ra \sim \pi_{\theta}}\!\left[\nabla_{\theta} \log \pi_{\theta}(\ra)\, A^{\pi_{\theta}}\right]
= \E_{\ra \sim \pi_{\theta}}
\begin{bmatrix}
   \dfrac{(\ra-\theta_1)}{\exp(2\theta_2)} A^{\pi_{\theta}} \\[1.2ex]
   \Big(-1 + \dfrac{(\ra-\theta_1)^2}{\exp(2\theta_2)}\Big) A^{\pi_{\theta}}
\end{bmatrix}.
\end{equation*}

To estimate this expectation in practice, at each parameter point $(\theta_1,\theta_2)$ we draw $N = 100$ i.i.d.\ action samples $\ra_j \sim \pi_{\theta}(\ra) = \gN(\ra\mid\theta_1,\exp(2\theta_2))$. Rewards are generated as $r(\ra_j) = -(\ra_j-\ra^\star)^2 + \epsilon_j$, with observation noise $\epsilon_j \sim \gN(0,1)$, and the advantage is computed relative to the empirical mean reward, $A_j^{\pi_{\theta}} = r(\ra_j) - \bar r$. This yields the Monte Carlo vanilla policy gradient estimator
\begin{equation*}
\vg_{_\mathrm{VPG}} = \frac{1}{N}\sum_{j=1}^{N}
\begin{bmatrix}
   \dfrac{(\ra_j-\theta_1)}{\exp(2\theta_2)} A_j^{\pi_{\theta}} \\[1.2ex]
   \Big(-1 + \dfrac{(\ra_j-\theta_1)^2}{\exp(2\theta_2)}\Big) A_j^{\pi_{\theta}}
\end{bmatrix}.
\end{equation*}

\paragraph{Natural policy gradient.}
The natural policy gradient rescales the vanilla gradient by the inverse Fisher information matrix,
\begin{equation*}
\vg_{_\mathrm{NPG}} = \mF^{-1}(\vtheta)\, \vg_{_\mathrm{VPG}}, \qquad
\mF(\vtheta) = \E_{\ra \sim \pi_{\theta}}\!\left[\nabla_{\theta}\log \pi_{\theta}(\ra)\,\nabla_{\theta}\log \pi_{\theta}(\ra)^\top\right].
\end{equation*}
Substituting the score function above, the Fisher matrix takes the form
\begin{equation*}
\mF(\vtheta) = \E_{\ra \sim \pi_{\theta}}
\begin{bmatrix}
\dfrac{(\ra-\theta_1)^2}{\exp(4\theta_2)} & \dfrac{(\ra-\theta_1)^3}{\exp(4\theta_2)} -\dfrac{(\ra-\theta_1)}{\exp(2\theta_2)} \\[1.4ex]
\dfrac{(\ra-\theta_1)^3}{\exp(4\theta_2)} -\dfrac{(\ra-\theta_1)}{\exp(2\theta_2)} & 1 - \dfrac{2(\ra-\theta_1)^2}{\exp(2\theta_2)} + \dfrac{(\ra-\theta_1)^4}{\exp(4\theta_2)}
\end{bmatrix}.
\end{equation*}
We evaluate this expectation in two ways: analytically, using the known moments of the Gaussian distribution, and empirically, using the same $N=100$ samples drawn for the vanilla gradient estimate. This produces two natural gradient variants, $\vg_{_\mathrm{Analytical}}$ and $\vg_{_\mathrm{Empirical}}$, which we compare in the main text.

\subsubsection*{Analytical natural policy gradient}
Writing the Fisher matrix entrywise as an expectation,
\begin{align*}
\mF_{\mathrm{Analytical}}(\vtheta) =
\begin{bmatrix}
\E_{\ra\sim \pi_{\theta}}\!\left[\dfrac{(\ra-\theta_1)^2}{\exp(4\theta_2)}\right] & \E_{\ra\sim \pi_{\theta}}\!\left[\dfrac{(\ra-\theta_1)^3}{\exp(4\theta_2)} -\dfrac{(\ra-\theta_1)}{\exp(2\theta_2)}\right] \\[1.4ex]
\E_{\ra\sim \pi_{\theta}}\!\left[\dfrac{(\ra-\theta_1)^3}{\exp(4\theta_2)} -\dfrac{(\ra-\theta_1)}{\exp(2\theta_2)}\right] & \E_{\ra\sim \pi_{\theta}}\!\left[1 - \dfrac{2(\ra-\theta_1)^2}{\exp(2\theta_2)} + \dfrac{(\ra-\theta_1)^4}{\exp(4\theta_2)}\right]
\end{bmatrix}.
\end{align*}
Since $\ra \sim \gN(\theta_1,\exp(2\theta_2))$, the centered variable $(\ra-\theta_1)$ is zero-mean Gaussian with variance $\exp(2\theta_2)$, so its raw moments follow directly from standard Gaussian moment identities:
\begin{align*}
\E[(\ra-\theta_1)] = 0, \qquad
\E[(\ra-\theta_1)^2] = \exp(2\theta_2), \qquad
\E[(\ra-\theta_1)^3] = 0, \qquad
\E[(\ra-\theta_1)^4] = 3\exp(4\theta_2).
\end{align*}
Substituting these moments, the off-diagonal terms vanish identically and the matrix reduces to a closed-form diagonal expression,
\begin{align*}
    \mF_{\mathrm{Analytical}}(\vtheta) =
    \begin{bmatrix}
    \exp(-2\theta_2) & 0 \\
    0 & 2
    \end{bmatrix},
    \qquad
    \mF^{-1}_{\mathrm{Analytical}}(\vtheta) =
    \begin{bmatrix}
    \exp(2\theta_2) & 0 \\
    0 & 1/2
    \end{bmatrix}.
\end{align*}
The resulting closed-form natural policy gradient is
\begin{equation*}
\vg_{_\mathrm{Analytical}} = \mF^{-1}_{\mathrm{Analytical}}(\vtheta)\, \vg_{_\mathrm{VPG}}.
\end{equation*}

\subsubsection*{Empirical natural policy gradient}
In Empirical-NPG, the Fisher matrix is estimated from the same $N=100$ sampled actions used for $\vg_{_\mathrm{VPG}}$:
\begin{equation*}
\mF_{\mathrm{Empirical}}(\vtheta) = \frac{1}{N}\sum_{j=1}^{N}
\begin{bmatrix}
\dfrac{(\ra_j-\theta_1)^2}{\exp(4\theta_2)} & \dfrac{(\ra_j-\theta_1)^3}{\exp(4\theta_2)} -\dfrac{(\ra_j-\theta_1)}{\exp(2\theta_2)} \\[1.4ex]
\dfrac{(\ra_j-\theta_1)^3}{\exp(4\theta_2)} -\dfrac{(\ra_j-\theta_1)}{\exp(2\theta_2)} & 1 - \dfrac{2(\ra_j-\theta_1)^2}{\exp(2\theta_2)} + \dfrac{(\ra_j-\theta_1)^4}{\exp(4\theta_2)}
\end{bmatrix}.
\end{equation*}
Unlike the analytical case, this finite-sample estimate is generally non-diagonal and noisy. The corresponding empirical natural policy gradient is
\begin{equation*}
\vg_{_\mathrm{Empirical}} = \mF^{-1}_{\mathrm{Empirical}}(\vtheta)\, \vg_{_\mathrm{VPG}}.
\end{equation*}

\section{Hyperparameters}
\label{app:hyperparameters}

\begin{table*}
\scriptsize
\centering
\begin{tabular}{c|l|c}
\toprule
\textbf{Algorithm} & \textbf{Hyperparameter} & \textbf{Value}  \\ \midrule
\multirow{11}{*}{\textbf{KPG (ours)}} & innovation scaling factor ($\kappa$) & $0.1$  \\
& fading memory factor ($\lambda$) & $5\times10^{-5}$ \\
& batch size ($N$) & $128$  \\
& number of policy iterations ($\gI$) & $40$K  \\
& rollout steps & $32$  \\
& parallel environments & $4$  \\
& value function optimizer & \emph{Adam}  \\
& value function learning rate & $1\times10^{-4}$  \\
& value function epochs & $5$  \\
& value function number of minibatches & $4$  \\
& GAE parameter ($\lambda_\mathrm{GAE}$) & $0.95$  \\
\midrule
\multirow{10}{*}{\textbf{TRPO}} & KL-divergence constraint ($\delta_\mathrm{KL}$) & $0.01$  \\
& conjugate gradient iterations & $10$ \\
& conjugate gradient damping coefficient & $0.1$  \\
& rollout steps & $256$  \\
& parallel environments & $16$  \\
& value function optimizer & \emph{SGD}  \\
& value function learning rate & $0.001$  \\
& value function epochs & $4$  \\
& value function number of minibatches & $8$  \\
& GAE parameter ($\lambda_\mathrm{GAE}$) & $0.95$  \\
\midrule
\multirow{8}{*}{\textbf{PPO}} & clipping coefficient & $0.2$  \\
& optimizer & \emph{Adam}  \\
& learning rate & $3\times10^{-4}$  \\
& rollout steps & $2048$  \\
& parallel environments & $5$  \\
& optimization epochs & $10$  \\
& number of minibatches & $32$  \\
& GAE parameter ($\lambda_\mathrm{GAE}$) & $0.95$  \\
\midrule
\multirow{10}{*}{\textbf{K-FAC}} & policy learning rate & $0.01$  \\
& policy optimization epochs & $4$  \\
& policy optimization number of minibatches & $8$  \\
& rollout steps & $256$  \\
& parallel environments & $32$  \\
& value function optimizer & \emph{Adam}  \\
& value function learning rate & $1\times10^{-3}$  \\
& value function epochs & $4$  \\
& value function number of minibatches & $8$  \\
& GAE parameter ($\lambda_\mathrm{GAE}$) & $0.95$  \\
\midrule
\multirow{10}{*}{\textbf{Diag-Fisher}} & policy learning rate & $0.05$   \\
& policy optimization epochs & $4$  \\
& policy optimization number of minibatches & $8$  \\
& rollout steps & $256$  \\
& parallel environments & $32$  \\
& value function optimizer & \emph{SGD}  \\
& value function learning rate & $0.001$  \\
& value function epochs & $4$  \\
& value function number of minibatches & $8$  \\
& GAE parameter ($\lambda_\mathrm{GAE}$) & $0.95$  \\
\bottomrule
\end{tabular}
\caption{Hyperparameter configurations used for policy optimization across the reinforcement learning benchmarks, including continuous-control MuJoCo tasks. The table reports the hyperparameter settings for the proposed KPG algorithm and the baseline optimization methods: TRPO, PPO, K-FAC, and Diag-Fisher.}
\label{tab:hyper}
\end{table*}


\newpage

\vskip 0.2in
\bibliography{bibliography}

\end{document}